\documentclass[letterpaper]{article} %
\usepackage{aaai2027}  %

\usepackage[hyphens]{url}  %
\usepackage{graphicx} %
\usepackage{natbib}  %
\usepackage{caption}

\usepackage{amsmath}
\usepackage{amssymb}
\usepackage{booktabs}
\usepackage{pifont}

\newtheorem{definition}{Definition}
\newtheorem{proposition}{Proposition}
\newtheorem{example}{Example}
\newtheorem{principle}{Principle}

\newtheorem{lemma}{Lemma}
\newenvironment{proof}[1][Proof]{%
  \par\smallskip\noindent\textit{#1.}\ }{%
  \hfill$\square$\par\smallskip}

\newcommand{\cmark}{\ding{51}}
\newcommand{\xmark}{\ding{55}}
\newcommand{\AS}{\mathbf{AF}}
\newcommand{\WAF}{\mathbf{W}}
\newcommand{\Att}{Att}

\newcommand{\A}{\mathcal{A}}
\newcommand{\C}{\mathcal{R}}
\newcommand{\g}{\mathtt{g}}
\newcommand{\pr}{\mathtt{pr}}
\newcommand{\st}{\mathtt{st}}
\newcommand{\PA}{P_\A}
\newcommand{\PC}{P_\C}
\newcommand{\I}{I}
\newcommand{\PRAF}{\mathbf{F}}
\newcommand{\PIF}{P^I_\PRAF}
\newcommand{\PXF}{P^{\sigma, S,X}}
\newcommand{\IN}{\ensuremath{\mathsf{IN}}}
\newcommand{\OUT}{\ensuremath{\mathsf{OUT}}}
\newcommand{\UNDEC}{\ensuremath{\mathsf{UNDEC}}}

\newcommand{\authoryear}[1]{\citeauthor{#1} (\citeyear{#1})}

\title{From Probabilistic Argumentation to Three-Valued Weighted Gradual Semantics}
\author{
  Alessio Zaninotto\textsuperscript{\rm 1},
  Nir Oren\textsuperscript{\rm 2},
  Bruno Yun\textsuperscript{\rm 3},
  Srdjan Vesic\textsuperscript{\rm 1}
}
\affiliations{
  \textsuperscript{\rm 1} CRIL, CNRS, Univ. Artois, Lens, France\\
  \textsuperscript{\rm 2} University of Aberdeen, Aberdeen, United Kingdom\\
  \textsuperscript{\rm 3} Université Lyon 1, INSA Lyon, CNRS, École Centrale de Lyon, Université Lumière Lyon 2, LIRIS, UMR5205, Villeurbanne, France\\
  zaninotto@cril.fr, n.oren@abdn.ac.uk, bruno.yun@liris.cnrs.fr, vesic@cril.fr
}

\begin{document}

\maketitle

\begin{abstract}
Acceptance-only approaches to argumentation fail to distinguish between an argument being \emph{rejected} and merely \emph{undecided}. We combine probabilistic argumentation frameworks (PrAFs) and weighted gradual semantics by interpreting an argument's weight as its probability of being present. We show how to replace uncertain attacks by uncertain arguments while preserving the label probabilities of all original arguments. On this basis, we define PrAF-based weighted gradual semantics for grounded, preferred and stable labellings under both sceptical and credulous inference. Our central contribution is a three-valued semantics that assigns to each argument a triple of degrees, corresponding to being accepted, rejected, and undecided. We study the resulting semantics axiomatically. We recall the standard single-valued principles, introduce new principles tailored to the three-valued setting, and characterise which principles each variant satisfies.
\end{abstract}

\begin{links}
	\link{Code}{https://github.com/jhudsy/probabilisticShape}
\end{links}

\section{Introduction}

Computational argumentation provides a principled way to reason with conflicting information. In Dung-style argumentation \cite{DBLP:journals/ai/Dung95}, a semantics determines which arguments are justified.
Two questions arise when some of the information is uncertain. Which arguments and attacks will be present? If an argument is present but fails to be accepted, is it rejected or does the conflict remain unresolved?

Probabilistic argumentation frameworks (PrAFs) address the first issue by associating probabilities with arguments and attacks~\cite{li2011probabilistic,hunter2013probabilistic,mantadelis2018normal}. These probabilities induce a distribution over frameworks, across which we can aggregate an argument's labels. Weighted gradual semantics assign each argument a numerical acceptability degree, allowing us to rank arguments~\cite{cayrol2005graduality,amgoud2017acceptability,DBLP:journals/ai/AmgoudDV22}. We connect the two approaches by interpreting the weight of an argument in a weighted argumentation framework (wAF) as its probability of presence. The following example illustrates what a single acceptance probability can hide.

\begin{figure}[t]
\centering
\includegraphics{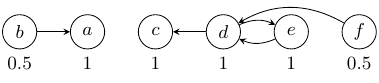}
\caption{Weighted argumentation framework for the Disneyland appointment example.}
\label{fig:intro}
\end{figure}
Imagine you are a teacher who must appoint one of two students, John or Sara, to go to Disneyland. Once you have chosen, the principal decides whether to approve the appointment and buy the ticket. The student can go if they pass the year and their parents give permission. Each decision is final. You construct the framework in Figure~\ref{fig:intro} using the following arguments.
\begin{align*}
a &: \text{\lq\lq John should be appointed.''}\\
b &: \text{\lq\lq John's parents refuse to let him go on the trip.''}\\
c &: \text{\lq\lq Sara should be appointed.''}\\
d &: \text{\lq\lq The principal thinks Sara has a poor grade record.''}\\
e &: \text{\lq\lq The principal thinks Sara's grades have improved.''}\\
f &: \text{\lq\lq I convince the principal that Sara will pass the year.''}
\end{align*}
The parents' refusal $b$ attacks $a$, the unfavourable assessment $d$ attacks $c$, the assessments $d$ and $e$ attack each other, and $f$ attacks $d$. You score both proposals before applying the one-seat rule, so $a$ and $c$ do not attack each other. Section~\ref{Sec:Discussion} explores the alternative.

The weights in Figure~\ref{fig:intro} give the probabilities that the arguments enter the evaluation. Argument $b$ is present exactly when John's parents refuse permission. You always make the case for Sara, but $f$ enters the framework exactly when you successfully persuade the principal. You take these events to be independent, with $w(b)=w(f)=0.5$.

Under grounded semantics, $a$ is accepted exactly when $b$ is absent, and $c$ exactly when $f$ is present. Both therefore have acceptance probability $0.5$. Yet when the parents refuse, $a$ is rejected. When persuasion fails, the two assessments remain in conflict and $c$ is undecided.

What information would allow you to distinguish the two proposals? We assign each argument a triple giving the probabilities of acceptance, rejection and undecidedness, in that order. John and Sara then receive $(0.5,0.5,0)$ and $(0.5,0,0.5)$, respectively. The teacher can use this distinction without having to build a preference for either outcome into the semantics.

Sections~\ref{sec:degrees} and~\ref{sec:triples} study the label-specific degrees and the resulting triples, respectively. Section~\ref{Sec:Discussion} addresses complexity and revisits the example.

\section{Related Work}

\paragraph{Probability and graduality.}
In the constellations approach, a PrAF induces a distribution over argumentation frameworks~\cite{li2011probabilistic,hunter2013probabilistic}. \authoryear{thimm2018probabilistic} define acceptance probabilities for arbitrary argument probabilities. For their graded semantics they fix a common presence probability $p$ for all arguments and rank them by their probability of acceptance. Our \IN{} degree recovers their grading for constant weights in the cases specified by Proposition~\ref{prop:thimm}. Our gradual semantics allows distinct initial weights and also covers stable semantics.

\authoryear{spaans2023graduality} apply gradual semantics to PrAFs and study which gradual principles carry over. We proceed in the other direction. Starting with a weighted framework, we use classical labellings of its induced graphs to define gradual degrees. This lets us ask which standard principles the probability of acceptance satisfies and which additional principles capture the interaction between the three degrees.

\paragraph{Three-valued and labelling-aware degrees.}
In classical labelling semantics each argument receives a single label. If the framework is certain and has a unique selected labelling, our triple is the unit vector corresponding to that label. Riveret et al.~\shortcite{riveret2018labelling,riveret2015boltzmann} place a distribution over labellings of a framework. Here each induced framework carries a probability. Within it, we ask whether some or all selected labellings assign a given label. There is no need to divide the world's probability among its labellings.

\authoryear{gabbay2016degrees} model undecidedness by adding a universal attacker in an equational approach. Fuzzy labellings~\cite{janssen2008fuzzy,wang2022fuzzy} yield triples via fuzzy reinstatement in a single framework. The bilateral semantics of \authoryear{wang2024bilateral} recursively compute acceptability and rejectability in one weighted graph. Our three coordinates measure label events across worlds. Example~\ref{ex:chain} illustrates how the probabilistic and fuzzy calculations differ.

\paragraph{Semantics with uncertainty.}
\authoryear{santini2018trustworthy} use opinion triangles to express subjective trust in arguments and attacks. An opinion $(b,d,u)$ with base rate $\alpha$ projects to the scalar probability $b+\alpha u$~\cite{josang2016subjective}. If the proposition concerns presence, this projection can supply an input presence probability. The coordinates of the opinion describe belief, disbelief and uncertainty about that input. Our output coordinates concern labels after evaluating the induced frameworks.
\section{Background}

We recall the extension-based semantics of \authoryear{DBLP:journals/ai/Dung95}.
\begin{definition}
    An argumentation framework (AF) is a pair $\AS = (\A,\C)$, where $\A$ is a finite set of arguments, and $\C \subseteq \A \times \A$ is a set of attacks between arguments.
\end{definition}

A set $X\subseteq\A$ is conflict-free iff no member attacks a member of $X$. It defends $z$ iff it attacks every attacker of $z$, where a set attacks an argument if one of its members does. A conflict-free set is admissible iff it defends each of its members. An admissible set is complete iff it contains every argument it defends. The grounded extension is the least complete set under inclusion. Preferred extensions are the maximal complete sets. A stable extension is a conflict-free set attacking every argument outside it.

Equivalently, we can describe these semantics by labelling each argument \IN, \OUT{} or \UNDEC.

\begin{definition}
A labelling $l:\A\to\{\IN,\OUT,\UNDEC\}$ is complete iff the following conditions hold for each $a\in\A$.
\begin{itemize}
  \item $l(a)=\IN$ iff $\forall b \in \A$ s.t. $(b,a) \in \C$, $l(b)=\OUT$.
  \item $l(a)=\OUT$ iff  $\exists b\in \A$ s.t. $(b,a) \in \C$, $l(b)=\IN$.
  \item $l(a)=\UNDEC$ iff $ \exists b \in \A, (b,a)\in \C$ s.t. $l(b)=\UNDEC$ and $\nexists c \in \A, (c,a) \in \C$ s.t. $l(c)=\IN$.
\end{itemize}
\end{definition}

A grounded labelling is the least complete labelling with respect to inclusion of its $\IN$-labelled arguments.
A preferred labelling is a complete labelling that is maximal with respect to inclusion of its $\IN$-labelled arguments.
A stable labelling is a complete labelling with no $\UNDEC$-labelled arguments.
Note that there is a one-to-one correspondence between grounded $(\g)$, preferred ($\pr$), and stable ($\st$) extensions and labellings.

\begin{definition}[PrAF]
    A probabilistic argumentation framework~\cite{li2011probabilistic} is a tuple $\PRAF = (\A,\PA,\C,\PC)$, where $(\A,\C)$ is an AF. The functions $\PA: \A \to [0,1]$ and $\PC: \C \to [0,1]$ assign probabilities to arguments and attacks, respectively.

An argumentation graph $\AS' =(\A',\C')$ is induced from $\PRAF$ iff all of the following hold:
\begin{itemize}
    \item $\A' \subseteq \A$, $\C' \subseteq \C \cap (\A' \times \A')$
    \item $\forall a \in \A$ s.t.\ $\PA(a) = 1, a \in \A'$
    \item $\forall (a,b) \in \C$ s.t.\ $\PC((a,b)) = 1$ and $a,b \in \A'$, $(a,b) \in \C'$.
\end{itemize}
\end{definition}

The set of all possible argumentation graphs induced from $\PRAF$ is denoted $\I(\PRAF).$

\begin{definition}
Given $\PRAF = (\A,\PA,\C,\PC)$ and an induced graph $\AS' =(\A',\C')$, the probability of $\AS'$ being induced from $\PRAF$ is:

\begin{multline}
\PIF(\AS') = \prod_{a \in \A'} \PA(a) \prod_{a \in \A \setminus \A'}(1 - \PA(a)) \\
\prod_{r \in \C'} \PC(r) \prod_{r \in \left( \C \cap (\A' \times \A')\right) \setminus \C'} (1 - \PC(r))
\end{multline}

\end{definition}

We sample arguments independently. Given the present arguments, we sample the attacks between them independently. The induced graphs have total probability one, i.e., $\sum_{\AS\in\I(\PRAF)}\PIF(\AS)=1$.
Under the constellations reading, a probability describes whether an argument is present in a possible world. Under the epistemic reading, it describes how strongly the argument is believed~\cite{hunter2013probabilistic}. The superscript $I$ in $\PIF(\AS)$ indicates the probability of inducing $\AS$.

\begin{definition}\label{def:label-event}
Given a PrAF $\PRAF$ and $\sigma\in\{\g,\pr,\st\}$, let $\mathcal L_\sigma(\AS)$ be the set of $\sigma$-labellings of an induced graph $\AS$. For $a\in\A$, $X\in\{\IN,\OUT,\UNDEC\}$, and $S\in\{s,c\}$, define
\[
\PXF_\PRAF(a)=\sum_{\AS\in\I(\PRAF)}\PIF(\AS)\delta_{\AS}^{\sigma,S,X}(a).
\]
The indicator $\delta_{\AS}^{\sigma,S,X}(a)$ is zero if $a$ is absent from $\AS$ or $\mathcal L_\sigma(\AS)=\emptyset$, and otherwise
\[
\begin{aligned}
\delta_{\AS}^{\sigma,c,X}(a)=1 &\Longleftrightarrow \exists\ell\in\mathcal L_\sigma(\AS):\ell(a)=X,\\
\delta_{\AS}^{\sigma,s,X}(a)=1 &\Longleftrightarrow \forall\ell\in\mathcal L_\sigma(\AS):\ell(a)=X.
\end{aligned}
\]
Credulous inference ($c$) requires some selected labelling to assign $X$ to $a$. Sceptical inference ($s$) requires every selected labelling to do so. In both modes a world contributes zero if $a$ is absent or if the selected family is empty, as can happen under stable semantics.
\end{definition}

For instance, in a world consisting of two arguments attacking each other, there are two preferred labellings. Either argument is \IN{} in one labelling and \OUT{} in the other. The world contributes its full probability to each of these two credulous events and zero to both sceptical events.

\begin{definition}[wAF]
A weighted argumentation framework is a triple $\WAF = (\A,\C,w)$, where $(\A,\C)$ is an AF and $w: \A \to [0,1]$ assigns each argument its initial weight~\cite{amgoud2017acceptability}.
\end{definition}

We write $\Att_{\WAF}(a) = \{b\in\A \mid (b,a)\in\C\}$ for the set of attackers of $a$. Given two weighted argumentation frameworks $\WAF=(\A,\C,w)$ and $\WAF'=(\A',\C',w')$ with $\A\cap\A'=\emptyset$, we let $\WAF\oplus\WAF' \,=\, (\A\cup\A',\, \C\cup\C',\, w\cup w')$ where $(w\cup w')(x)=w(x)$ for $x\in\A$ and $(w\cup w')(x)=w'(x)$ for $x\in\A'$.
We allow directed paths of length zero. An \emph{isomorphism} $f:\WAF\to\WAF'$ is a bijection $f:\A\to\A'$ such that $w'(f(a))=w(a)$ for all $a\in\A$ and $(a,b)\in\C$ iff $(f(a),f(b))\in\C'$.
\section{Label-Specific Gradual Semantics}\label{sec:degrees}

A weighted gradual semantics assigns each argument a degree in $[0,1]$ based on its weight and the attack graph~\cite{cayrol2005graduality,amgoud2017acceptability,DBLP:journals/ai/AmgoudDV22}. We sample each argument independently with probability equal to its weight and retain every attack between sampled arguments.

\begin{definition}[Label-specific degree]\label{def:single-value}
Given a wAF $\WAF=(\A,\C,w)$ and $B\subseteq\A$, let
$G_B=(B,\C\cap(B\times B))$ and
$q_w(B)=\prod_{b\in B}w(b)\prod_{b\in\A\setminus B}(1-w(b))$.
For $\sigma\in\{\g,\pr,\st\}$, $S\in\{s,c\}$,
$X\in\{\IN,\OUT,\UNDEC\}$ and $a\in\A$, define
\[
\deg^\WAF_{\Gamma^{\sigma,S,X}_{\mathrm{PrAF}}}(a)
=\sum_{B\subseteq\A}q_w(B)\delta_{G_B}^{\sigma,S,X}(a).
\]
\end{definition}

Setting $\PA(a)=w(a)$ and $\PC(r)=1$ gives the PrAF $\PRAF_\WAF$ associated with $\WAF$. Each of its induced graphs $G_B$ has probability $q_w(B)$. Subsets omitting a certain argument contribute zero. Thus the sum in Definition~\ref{def:single-value} is the label probability $P^{\sigma,S,X}_{\PRAF_\WAF}(a)$ of Definition~\ref{def:label-event}. Conversely, restricting ourselves to certain attacks does not cost us any label probabilities if we allow auxiliary arguments.

\begin{lemma}[Eliminating uncertain attacks]\label{prop:recast}
For any independent PrAF $\PRAF$, there is a polynomial-size PrAF $\PRAF'$ with certain attacks that preserves $P^{\sigma,S,X}_\PRAF(a)$ for every original argument $a$, label $X$, semantics $\sigma$ and mode $S$.
\end{lemma}

\begin{proof}[Proof sketch]
Replace each uncertain attack $u\to v$ by $u\to a^1\to a^2\to v$, with $a^1$ certain and $a^2$ carrying the attack probability $p$~\cite{mantadelis2018normal}. \authoryear{alfano2022incomplete} prove extension preservation for the corresponding construction on incomplete frameworks.

When both endpoints are present, $a^2$ determines whether the original attack occurs. When an endpoint is missing, either choice for $a^2$ represents the same original world. The two factors $p$ and $1-p$ for this choice sum to one. Grouping the new worlds by the old world they represent therefore recovers its probability.

With $u$ present, $a^1$ exchanges \IN{} and \OUT{} and preserves \UNDEC{}, so a present $a^2$ has the same label as $u$. With $u$ absent, $a^1$ is \IN{} and a present $a^2$ is \OUT{}. The auxiliary labels are thus forced. Restriction to the original arguments gives a bijection on complete labellings that preserves and reflects inclusion of \IN{} sets and preserves the absence of \UNDEC{}. This gives the correspondence for all three semantics, hence for both modes (Supp. Sec.~1).
\end{proof}

\begin{proposition}[Constant-weight grading]\label{prop:thimm}
If $w(a)=p$ for all $a$, our \IN{} degree agrees with the grading of \authoryear{thimm2018probabilistic} for matching grounded and preferred modes. Their sceptical and credulous complete grades coincide with our grounded and credulous preferred grades, respectively.
\end{proposition}
\begin{proof}
Both constructions sum the masses $p^{|B|}(1-p)^{|\A\setminus B|}$ of the worlds that accept the argument. In each world, the grounded extension is the least complete extension, and every complete extension is contained in a preferred one. Since preferred extensions are complete, the two complete-mode correspondences follow.
\end{proof}

\begin{proposition}[Multi-affinity]\label{prop:multilinear}
For a fixed attack graph each label-specific degree is multi-affine in the individual weights.
\end{proposition}
\begin{proof}
In each summand of Definition~\ref{def:single-value} every weight occurs in exactly one affine factor and the indicator is independent of the weights.
\end{proof}

With all other weights fixed, a degree at $w(b)=p$ interpolates linearly between its values with $b$ absent and $b$ certain.

\begin{example}[A three-node chain]\label{ex:chain}
For $a\to b\to c$ with weights $(\alpha,\beta,\gamma)$, the grounded \IN{} degree of $c$ is $\gamma(1-\beta+\alpha\beta)$. Indeed, $c$ must be present, and $b$ must be absent or defeated by $a$. At weights $(1/4,1/3,1/2)$ this gives $3/8$. The complete fuzzy \IN{} degree, with attack degrees $1$, is $\min\{\max\{\alpha,1-\beta\},\gamma\}=1/2$ at those weights~\cite{wang2022fuzzy}.
\end{example}

\begin{table}[t]
\centering
\small
\begin{tabular*}{\columnwidth}{@{\extracolsep{\fill}}l@{\quad}c@{\quad}c@{\quad}c@{\quad}c@{\quad}c@{}}
\toprule
Principle & $\g$ & $\pr,s$ & $\pr,c$ & $\st,s$ & $\st,c$\\
\midrule
\text{Anonymity} & \cmark & \cmark & \cmark & \cmark & \cmark\\
\text{Independence} & \cmark & \cmark & \cmark & \xmark & \xmark\\
\text{Directionality} & \cmark & \cmark & \cmark & \xmark & \xmark\\
\text{Maximality} & \cmark & \cmark & \cmark & \xmark & \xmark\\
\text{Weakening} & \cmark & \cmark & \cmark & \cmark & \cmark\\
\text{Strict Weakening} & \cmark & \cmark & \xmark & \cmark & \xmark\\
\text{Weakening Soundness} & \xmark & \xmark & \xmark & \xmark & \xmark\\
\text{Resilience} & \xmark & \xmark & \xmark & \xmark & \xmark\\
\text{Proportionality} & \xmark & \xmark & \xmark & \xmark & \xmark\\
\text{Strict Proportionality} & \xmark & \xmark & \xmark & \xmark & \xmark\\
\text{Monotony} & \xmark & \xmark & \xmark & \xmark & \xmark\\
\text{Neutrality} & \xmark & \xmark & \xmark & \xmark & \xmark\\
\text{Reinforcement} & \xmark & \xmark & \xmark & \xmark & \xmark\\
\text{Strict Reinforcement} & \xmark & \xmark & \xmark & \xmark & \xmark\\
\text{Symmetry} & \xmark & \xmark & \xmark & \xmark & \xmark\\
\text{Equivalence} & \xmark & \xmark & \xmark & \xmark & \xmark\\
\text{Invariance} & \xmark & \xmark & \xmark & \xmark & \xmark\\
\text{Strict Invariance} & \xmark & \xmark & \xmark & \xmark & \xmark\\
\text{Cardinality Precedence (CP)} & \xmark & \xmark & \xmark & \xmark & \xmark\\
\text{Quality Precedence (QP)} & \xmark & \xmark & \xmark & \xmark & \xmark\\
\text{Compensation} & \cmark & \cmark & \cmark & \cmark & \cmark\\
\bottomrule
\end{tabular*}
\caption{Standard principles for the \IN{} degree. Grounded ($\g$) has one column because sceptical ($s$) and credulous ($c$) inference coincide.}
\label{tab:principles-vs-semantics}
\end{table}

\paragraph{Standard principles.}
We apply the standard gradual-semantics principles to the \IN{} degrees~\cite{amgoud2017acceptability,DBLP:journals/ai/AmgoudDV22}. Section~2 of the supplement gives the formal definitions.

\textbf{Anonymity}, \textbf{independence} and \textbf{directionality} say that the degree of an argument $a$ is preserved under isomorphisms, the addition of a disconnected component, and the addition of an attack whose target is neither $a$ nor an argument that can reach $a$, respectively.

\textbf{Maximality} gives an unattacked argument its initial weight. \textbf{Resilience} requires every argument of positive weight to have positive degree. \textbf{Weakening} says that a target with a positive-degree attacker has degree at most its own weight. \textbf{Strict weakening} makes the bound strict for targets of positive weight. \textbf{Weakening soundness} requires a positive-degree attacker whenever a degree falls below its weight.

\textbf{Proportionality} compares arguments with identical attackers. If $w(a)\geq w(b)$, then $a$ must score at least as high as $b$. \textbf{Strict proportionality} requires a higher degree for the heavier argument if its degree is positive.

The remaining comparisons concern equally weighted targets within a single framework.

\textbf{Symmetry}, \textbf{equivalence} and \textbf{neutrality} require a tie when the targets have identical attackers, their attackers match one-to-one by degree, or one target is unattacked and the other has a single zero-degree attacker, respectively.

\textbf{Monotony} favours the target whose attackers form a subset of the other's, allowing ties.

With one attacker each, \textbf{reinforcement} favours the target facing the weaker attacker, allowing ties and requiring a tie for equally strong attackers. \textbf{Strict reinforcement} requires a strict preference when the attackers differ in degree and the favoured target has positive degree.

\textbf{Invariance} preserves a weak ordering when each target gains one attacker and the two new attackers have equal degrees. \textbf{Strict invariance} preserves a strict ordering provided the initially favoured target still has positive degree.

\textbf{Cardinality precedence} (CP) favours fewer positive-degree attackers. \textbf{Quality precedence} (QP) compares only the highest attacker degrees, taking the maximum to be zero for an unattacked target. It favours the lower maximum. Both require a strict preference when the favoured target has positive degree. \textbf{Compensation} holds when both CP and QP fail.

Table~\ref{tab:principles-vs-semantics} shows that the choice of reasoning mode already matters for strict weakening. In a certain two-cycle, each argument has credulous \IN{} degree one under preferred and stable semantics. Each therefore retains its full weight despite having an attacker of degree one. The two arguments are accepted in different labellings (Supp. Prop.~5).

\paragraph{Why principles fail.}
A failure in Table~\ref{tab:principles-vs-semantics} can already occur in a certain framework, as for resilience and weakening soundness~\cite[Sec.~4]{DBLP:journals/ai/AmgoudDV22}. Other failures arise when we aggregate over worlds. Four mechanisms account for many of the entries.

\emph{Absence of stable labellings.} Even a disconnected, certain self-attacker can leave a world without a stable labelling. Every argument then loses that world's contribution (Supp. Props.~2--4, 26, 29).

\emph{Undecided attackers.} Even with all weights equal to $1$, a self-attacking $b$ with no other attacker is \UNDEC{} under grounded and preferred semantics. If $b$ is the only attacker of $a$, then $a$ is also \UNDEC{}. Thus $a$ loses all its \IN{} degree although its only attacker has zero \IN{} degree (Supp. Props.~6, 11, 12, 16).

\emph{Outgoing attacks.} An argument's presence can change the label of its own attacker (Supp. Props.~8--10, 14, 15). In the symmetry counterexample (Supp. Prop.~14), $a$ and $b$ have the same weight and sole attacker $c$. Whenever $b$ is present, it closes the cycle $b\to d\to c\to b$ and neither target can be accepted. When $b$ is absent, $d$ defeats $c$, so $a$ is accepted whenever present. Thus only $a$ has positive \IN{} degree, even though $a$ and $b$ have the same label whenever both are present and a labelling is selected.

\emph{Multiplicative effects.} Suppose a certain argument $a$ is attacked by several unattacked arguments and there are no other attacks. It is accepted exactly when all its attackers are absent. Its degree is therefore $\prod_{b\in\Att_\WAF(a)}(1-w(b))$. Several weak attackers can outweigh one strong attacker or vice versa (Supp. Prop.~18). Hence CP and QP fail, as for DF-QuAD~\cite[Thm.~6]{DBLP:journals/ai/AmgoudDV22}.

\subsection{Complexity}
A wAF with $n$ weights strictly between $0$ and $1$ induces $2^n$ worlds of positive probability. The lower bounds below hold with certain attacks.

\begin{proposition}[Component hardness]\label{prop:complexity}
For wAFs with weights in \((0,1)\), exact \IN{} and \OUT{} degrees are $\mathrm{FP}^{\#\mathrm P}$-hard under polynomial-time Turing reductions for all the semantics and modes considered. Exact \UNDEC{} degrees are equally hard for grounded and preferred semantics. For stable semantics the \UNDEC{} degree is zero.
\end{proposition}
\begin{proof}[Proof sketch]
The \IN{} lower bound already holds on acyclic graphs~\cite[Sec.~3.2]{fazzinga2017credulous}. We give a circuit version of the counting argument. Encode each Boolean variable by an unattacked argument of weight $1/2$. Its presence means true. Write the formula as a circuit of NOR gates and represent each gate by a certain argument attacked by its inputs. In topological order, a gate is \IN{} exactly when none of its inputs is \IN{}. The unique complete labelling is grounded, preferred and stable. Thus for a circuit on $n$ variables the \IN{} degree of its output is the number of satisfying assignments divided by $2^n$, in either mode.

Write $X_S(a)$ for the degree of label $X$ in mode $S$ at a fixed semantics. To transfer the bound to \OUT{}, add a certain argument $g$ attacked only by the queried argument $a$, with no outgoing attacks. It is \OUT{} exactly when $a$ is \IN{}, so $\OUT_S(g)=\IN_S(a)$.

For \UNDEC{}, add the self-attack $g\to g$ as well. Now $g$ cannot be \IN{}. It is \OUT{} if $a$ is \IN{} and \UNDEC{} otherwise, including when $a$ is absent. Hence $g$ is \UNDEC{} in every selected labelling exactly when none accepts $a$, and in some labelling exactly when they do not all accept $a$. For grounded and preferred semantics this gives
\[
\UNDEC_s(g)=1-\IN_c(a),\quad
\UNDEC_c(g)=1-\IN_s(a).
\]
Section~3 of the supplement proves both correspondences.
\end{proof}
Exact algorithms for restricted graphs include the tree-decomposition methods of \authoryear{popescu2024advancing} for complete extension probabilities and the acyclic acceptance algorithms of \authoryear{bistarelli2025acyclic}.

\section{Three-Valued Gradual Semantics}\label{sec:triples}

We now combine the three label-specific probabilities.

\begin{definition}
A three-valued (weighted) gradual semantics maps each weighted argumentation framework $\WAF=(\A,\C,w)$ to a degree function $\deg_{\Lambda}^{\WAF}: \A \to [0,1]^3$.
\end{definition}

\begin{definition}[Three-valued degree]\label{def:triple}
For each $\sigma$ and $S$ of Definition~\ref{def:single-value},
$\deg^\WAF_{\Lambda^{\sigma,S}_{\mathrm{PrAF}}}(a)$ is the triple of label-specific degrees in the order $(\IN,\OUT,\UNDEC)$. Equivalently, its $X$-coordinate is $P^{\sigma,S,X}_{\PRAF_\WAF}(a)$ for the associated PrAF defined in Section~\ref{sec:degrees}.
\end{definition}

\paragraph{Comparing proposals.}
The application determines how to rank triples.

\begin{example}[Disneyland]\label{example:disneyland}
In Figure~\ref{fig:intro}, the grounded triples are $(0.5,0.5,0)$ for John and $(0.5,0,0.5)$ for Sara. Ranking by \IN{} alone gives a tie. A teacher who prefers an unresolved outcome to rejection can break such ties by lower \OUT{}, favouring Sara. A teacher who values a definite answer may instead break ties by lower \UNDEC{}, favouring John.
\end{example}

Alternatively, one proposal \emph{dominates} another if its \IN{} degree is at least as high and its \OUT{} degree at most as high, with one inequality strict. Sara dominates John by this rule. If one proposal has both a higher \IN{} degree and a higher \OUT{} degree, dominance leaves the two incomparable.

\paragraph{Interpreting the sum.}
Each coordinate is a probability, yet their sum can exceed one. To see why, keep the same weights and switch to preferred semantics. When $f$ is present, all preferred labellings accept $c$. When $f$ is absent, the conflict between $d$ and $e$ has two preferred resolutions. Accepting $d$ rejects $c$, whereas accepting $e$ rejects $d$ and accepts $c$. Thus Sara's triples are
\[
  \underbrace{(0.5,0,0)}_{\text{sceptical}}
  \qquad\text{and}\qquad
  \underbrace{(1,0.5,0)}_{\text{credulous}}.
\]
The worlds in which $f$ is absent have total probability $0.5$. We count that probability twice under credulous inference and omit it under sceptical inference. The preferred labellings disagree on $c$ without either of them labelling it \UNDEC{}.

\begin{proposition}[Mode-dependent conservation]\label{prop:conservation}
Let $\WAF=(\A,\C,w)$, $a\in \A$, and write
$\deg^{\WAF}_{\Lambda^{\sigma,S}_{\mathrm{PrAF}}}(a)=(x,y,z)$. Then:
\begin{enumerate}
  \item (grounded, unique labelling) \quad $x+y+z = w(a)$;
  \item (sceptical preferred/stable) \quad $x+y+z \le w(a)$;
  \item (credulous preferred) \quad $x+y+z \ge w(a)$.
\end{enumerate}
\end{proposition}

\begin{proof}
Fix a world containing $a$. Count how many of the three label events hold for $a$ in this world. The grounded labelling gives exactly one. Under sceptical inference the count is one if the selected family is nonempty and unanimous on $a$, and zero otherwise. Under credulous inference the count is the number of distinct labels assigned to $a$ by the selected labellings. There is always a preferred labelling, so this last count is at least one for preferred semantics. Multiplying each count by the world's probability and summing gives the claims, since the worlds containing $a$ have total probability $w(a)$.
\end{proof}

For grounded semantics and $w(a)>0$, dividing $(x,y,z)$ by $w(a)$ gives the conditional distribution of the label given presence. Under sceptical inference the deficit $w(a)-x-y-z$ measures the probability that $a$ is present but its label is contested or no labelling is selected.

For credulous stable inference the sum can lie on either side of $w(a)$. In a certain two-cycle, each argument is \IN{} in one stable labelling and \OUT{} in the other, giving $(1,1,0)$. A certain self-attacker on its own has no stable labelling and receives $(0,0,0)$.

\paragraph{Principles for triples.}
We write $D_\WAF(a)=\deg^\WAF_\Lambda(a)=(x_a,y_a,z_a)$, in the order $(\IN,\OUT,\UNDEC)$. A semantics $\Lambda$ satisfies a principle iff its condition holds for all frameworks $\WAF=(\A,\C,w)$ and all indicated arguments.

The first three principles concern structural changes.

\begin{principle}[3-valued Anonymity]
For every isomorphism $f:\WAF\to\WAF'$, $\deg^\WAF_\Lambda(a)=\deg^{\WAF'}_\Lambda(f(a))$.
\end{principle}

\begin{principle}[3-valued Independence]
For every $\WAF'$ disjoint from $\WAF$, $\deg^\WAF_\Lambda(a)=\deg^{\WAF\oplus\WAF'}_\Lambda(a)$ for all $a\in\A$.
\end{principle}

\begin{principle}[3-valued Directionality]
Let $\WAF'=(\A,\C\cup\{(a,b)\},w)$. If there is no directed path from $b$ to $u$ in $\WAF$, then $\deg^\WAF_\Lambda(u)=\deg^{\WAF'}_\Lambda(u)$.
\end{principle}

The next three principles compare the sum of the label degrees with the initial weight. Proposition~\ref{prop:conservation} explains why the direction of the inequality depends on the mode of inference.

\begin{principle}[Probability conservation]
For each $a\in\A$, $x_a+y_a+z_a=w(a)$.
\end{principle}

\begin{principle}[Probability underestimation]
For each $a\in\A$, $x_a+y_a+z_a\leq w(a)$.
\end{principle}

\begin{principle}[Probability overestimation]
For each $a\in\A$, $x_a+y_a+z_a\geq w(a)$.
\end{principle}

Conservation amounts to satisfying both inequalities. We can also ask whether one coordinate reaches the argument's full weight. For our semantics each label event requires the argument to be present, so $w(a)$ bounds each coordinate from above.

\begin{principle}[Probability assignment]
At least one of $x_a$, $y_a$ and $z_a$ equals $w(a)$.
\end{principle}

We use this principle as a benchmark for comparison with classical labellings. With all weights in $\{0,1\}$, the only world of positive probability has a unique grounded labelling. Each present argument receives its entire weight on one label. Yet for $a\to b$ with $w(a)=1/2$ and $w(b)=1$, every variant gives $b$ the triple $(1/2,1/2,0)$ (Supp. Prop.~25). The presence or absence of the attacker decides which of two labels $b$ receives. Thus even a unique labelling in every world does not guarantee assignment. Assignment implies overestimation since all coordinates are nonnegative.

We next ask how the labels of the attackers constrain the triple of their target.

\begin{principle}[3-valued Maximality]
If $\Att_\WAF(a)=\emptyset$, then $\deg^\WAF_\Lambda(a)=(w(a),0,0)$.
\end{principle}

\begin{principle}[3-valued \textsc{undec} propagation]\label{prin:propagation}
If $w(a)>0$, $z_b>0$ for some attacker $b$ of $a$ and $x_c<1$ for every attacker $c$ of $a$, then $z_a>0$.
\end{principle}

\begin{principle}[Attack effectiveness]\label{prin:effectiveness}
If $w(a)>0$ and $x_b>0$ for some attacker $b$ of $a$, then $y_a>0$.
\end{principle}

\begin{principle}[3-valued Neutrality]
Let $a$ and $b$ have equal weights. If $a$ is unattacked and $b$ has a sole attacker $c$ with $\deg^\WAF_\Lambda(c)=(0,1,0)$, then $\deg^\WAF_\Lambda(a)=\deg^\WAF_\Lambda(b)$.
\end{principle}

Can one component force every degree to vanish, even after adding arbitrary disjoint components?

\begin{principle}[3-valued crash resistance]
There is no $\WAF$ in which all arguments receive $(0,0,0)$ and for which all arguments in $\WAF\oplus\WAF'$ also receive $(0,0,0)$ for every disjoint $\WAF'$.
\end{principle}

\begin{table}[t]
\centering
\small
\begin{tabular*}{\columnwidth}{@{\extracolsep{\fill}}l@{\quad}c@{\quad}c@{\quad}c@{\quad}c@{\quad}c@{}}
\toprule
Principle & $\g$ & $\pr,s$ & $\pr,c$ & $\st,s$ & $\st,c$\\
\midrule
\text{3-valued Anonymity} & \cmark & \cmark & \cmark & \cmark & \cmark\\
\text{3-valued Independence} & \cmark & \cmark & \cmark & \xmark & \xmark\\
\text{3-valued Directionality} & \cmark & \cmark & \cmark & \xmark & \xmark\\
\text{Probability conservation} & \cmark & \xmark & \xmark & \xmark & \xmark\\
\text{Probability underestimation} & \cmark & \cmark & \xmark & \cmark & \xmark\\
\text{Probability overestimation} & \cmark & \xmark & \cmark & \xmark & \xmark\\
\text{Probability assignment} & \xmark & \xmark & \xmark & \xmark & \xmark\\
\text{3-valued Maximality} & \cmark & \cmark & \cmark & \xmark & \xmark\\
\text{3-valued \textsc{undec} propagation} & \xmark & \xmark & \xmark & \cmark$^*$ & \cmark$^*$\\
\text{Attack effectiveness} & \xmark & \xmark & \cmark & \xmark & \cmark\\
\text{3-valued Neutrality} & \cmark & \cmark & \cmark & \cmark & \cmark\\
\text{3-valued crash resistance} & \cmark & \cmark & \cmark & \xmark & \xmark\\
\bottomrule
\end{tabular*}
\caption{Satisfaction of the 12 three-valued principles. Columns follow Table~\ref{tab:principles-vs-semantics}. $^*$~Trivially satisfied for the stable semantics. (Supp. Prop.~31).}
\label{tab:3v-principles}
\end{table}

\begin{proposition}\label{prop:3v-characterisation}
The three-valued degrees satisfy the principles as shown in Table~\ref{tab:3v-principles}.
\end{proposition}

The five columns in Table~\ref{tab:3v-principles} are all distinct. Grounded and sceptical preferred semantics satisfy exactly the same principles in Table~\ref{tab:principles-vs-semantics}, yet probability conservation separates them here. For Sara, the sum drops from $1$ to $0.5$ because the preferred labellings disagree when $f$ is absent.

The proofs of anonymity, independence and directionality apply componentwise (Supp. Props.~19--21). For instance, a disjoint component preserves each original label event under grounded and preferred semantics but may preclude stable labellings. Lemma~\ref{prop:recast} alone does not establish these results, since preserving labels need not preserve graph structure. Supplementary Propositions~22--31 treat the remaining principles. Even the set of largest coordinates can depend on the mode (Supp. Prop.~32).

\paragraph{Why marginal degrees can mislead.}
The rules for complete labellings relate arguments in the same world and labelling. Principles~\ref{prin:propagation} and~\ref{prin:effectiveness} lose this information in different ways.

\begin{figure}[t]
\centering
\includegraphics{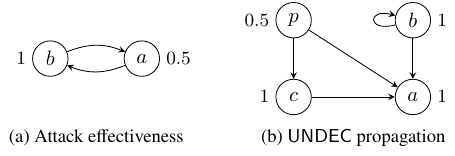}
\caption{Counterexamples to Principles~\ref{prin:effectiveness} and~\ref{prin:propagation}. In each graph the target is $a$.}
\label{fig:marginals}
\end{figure}

\emph{The target may be absent.}
In Figure~\ref{fig:marginals}(a), grounded semantics labels $b$ as \IN{} when $a$ is absent. When $a$ is present, both are \UNDEC{}. Thus $b$ has positive \IN{} degree, yet $a$ has zero \OUT{} degree. This refutes attack effectiveness (Supp. Prop.~30).

\emph{The decisive attacker may vary.}
In Figure~\ref{fig:marginals}(b), $a$ is present in every world and only $p$ is uncertain. Under grounded and preferred semantics, $b$ is always \UNDEC{}. When $p$ is absent, $c$ is \IN{}. When $p$ is present, $p$ itself is \IN{}. Hence each attacker has \IN{} degree below one, yet some attacker is \IN{} in every world. The target is always \OUT{}, refuting \UNDEC{} propagation (Supp. Prop.~31). The principle holds vacuously under stable semantics because stable labellings have no \UNDEC{} labels.

\paragraph{What holds within a world.}
Fix a world of positive probability containing $a$. In a complete labelling, an \IN{} attacker forces $a$ to be \OUT{}. An \UNDEC{} attacker in the absence of any \IN{} attacker forces $a$ to be \UNDEC{}. For either conclusion, one selected labelling satisfying the premise suffices for a positive credulous degree. For a positive sceptical degree it suffices that the selected family is nonempty and that every member satisfies the premise. The attacker witnessing the premise may vary between labellings.

\paragraph{Why credulous attack effectiveness holds.}
Suppose $b$ attacks $a$, $w(a)>0$ and some preferred extension $E$ in a world of positive probability contains $b$. If $a$ is present, $E$ already witnesses its rejection. Otherwise add $a$ to this world. Independence ensures that the resulting world has positive probability. The set $E$ remains admissible because $b$ defends it against every new attack from $a$. A preferred extension containing $E$ therefore witnesses $a$ being \OUT{}. A stable extension containing $b$ remains stable because it attacks the only new argument (Supp. Prop.~30).
\section{Discussion}\label{Sec:Discussion}

\paragraph{Correlated worlds.}
Definitions~\ref{def:single-value} and~\ref{def:triple} naturally extend to correlated worlds by replacing $q_w$ with an arbitrary joint distribution over subsets of $\A$. Proposition~\ref{prop:conservation} still holds when $w(a)$ is interpreted as the marginal probability of $a$ being present. The degrees remain linear in the world probabilities. The marginal weights alone no longer determine the degrees. The product formula and multi-affinity in the individual weights (Proposition~\ref{prop:multilinear}) are therefore no longer guaranteed. Our proof of probability preservation in Lemma~\ref{prop:recast} also uses independence.

For example, an XOR constraint can require exactly one of the two appointment arguments to be present in each world~\cite{fazzinga2019beyond}. The two proposals are then never evaluated together. Translating an incomplete AF into an independent PrAF over the same arguments while preserving its quantitative answers can
be computationally costly~\cite{fazzinga2024quantitative}.

\paragraph{Mutual attacks and the one-seat rule.}
In Figure~\ref{fig:intro}, both proposals are present in every world. Adding $a\leftrightarrow c$ keeps the same distribution over argument sets but changes how the proposals are evaluated together. Table~\ref{tab:appointment} shows the effect. For instance, if John's parents do not object and the teacher successfully persuades the principal, both proposals were originally \IN{}. With mutual attacks, neither proposal has a defence against the other in the grounded extension, so both become \UNDEC{}.

\begin{table}[t]
\centering
\begin{tabular*}{\columnwidth}{@{\extracolsep{\fill}}cc cc cc@{}}
\toprule
\multicolumn{2}{c}{Present} & \multicolumn{2}{c}{Figure~\ref{fig:intro}} & \multicolumn{2}{c}{With $a\leftrightarrow c$}\\
\cmidrule(lr){1-2}\cmidrule(lr){3-4}\cmidrule(l){5-6}
$b$ & $f$ & John & Sara & John & Sara\\
\midrule
No & No & \IN & \UNDEC & \UNDEC & \UNDEC\\
No & Yes & \IN & \IN & \UNDEC & \UNDEC\\
Yes & No & \OUT & \UNDEC & \OUT & \UNDEC\\
Yes & Yes & \OUT & \IN & \OUT & \IN\\
\bottomrule
\end{tabular*}
\caption{Grounded labels for the four combinations of parental refusal ($b$) and successful persuasion ($f$). Each row has probability $1/4$ under independence.}
\label{tab:appointment}
\end{table}

The new grounded triples are $(0,0.5,0.5)$ for John and $(0.25,0,0.75)$ for Sara. Sara is \IN{} exactly when John's parents refuse permission and the teacher successfully persuades the principal.

We find this choice more clear-cut than the story suggests. Sara now ranks higher on \IN{} alone and also has a lower \OUT{} degree. In the original example the candidates tie on \IN{}, and the choice depends on how the teacher weighs rejection against undecidedness. Applying the one-seat rule after scoring also lets the teacher reuse the scores if the number of places changes.

\paragraph{Verification.}
The accompanying script uses exact rational arithmetic to reproduce the counterexamples, the numerical example and both appointment graphs. It checks the rows of Table~\ref{tab:appointment} and the two endpoints of this range. For the hardness gadgets it tests all $16$ directed two-argument graphs, including loops, with all $9$ assignments of weights from $\{0,1/2,1\}$. Section~6 of the supplement gives the command and lists the propositions checked.

We also provided an interactive implementation that approximates the three-valued degrees via Monte Carlo sampling.
\section{Conclusion}

Interpreting weights as probabilities of presence connects probabilistic argumentation with weighted gradual semantics. We represented independent PrAFs as wAFs using two new arguments per uncertain attack. This preserves the original label probabilities under grounded, preferred and stable semantics in both reasoning modes.

Reporting \IN{}, \OUT{} and \UNDEC{} separately distinguishes proposals that tie on acceptance alone. We established multi-affinity and mode-dependent conservation, and provided axiomatic characterisations for both the acceptance projection and the triple. Exact evaluation is $\mathrm{FP}^{\#\mathrm P}$-hard for every component except stable \UNDEC{}, which is always zero.

Future work includes developing scalable exact and approximate algorithms, extending the construction to further semantics, and determining which combinations of three-valued principles characterise canonical variants. We also plan to compare decision rules for ordering triples in $[0,1]^3$.
\section*{Acknoledgements}

Alessio Zaninotto and Srdjan Vesic benefited from the support of the project AGGREEY ANR-22-CE23-0005 of the French National Research Agency (ANR).

\bibliography{references}
\end{document}


\maketitle

Section~1 proves the compilation lemma. Section~\ref{app:principles} gives the formal definitions of the 21 principles for the acceptance degree. Sections~3 and~\ref{app:numerical-example} provide the hardness proof and a numerical example. Section~\ref{app:proofs} proves the results for both families of principles. Section~\ref{app:verify} explains how to reproduce the finite checks.

\section{Eliminating Uncertain Attacks}
\begin{lemma}\label{prop:recast}
For any independent PrAF there is a polynomial-size PrAF with only
certain attacks that preserves every original argument's label
probability for all semantics and modes considered. The construction builds on work by \citet{mantadelis2018normal} and \citet{alfano2022incomplete}.
\end{lemma}
\begin{proof}
Let $U=\{r\in\C\mid\PC(r)<1\}$. For every $r=(u,v)\in U$, introduce fresh arguments $a^1_r,a^2_r$, retain the attacks in $\C\setminus U$, and replace $r$ by
\[
u\longrightarrow a^1_r\longrightarrow a^2_r\longrightarrow v.
\]
Let $\PA'$ agree with $\PA$ on $\A$, set $\PA'(a^1_r)=1$ and $\PA'(a^2_r)=\PC(r)$, and assign probability $1$ to every resulting attack. This defines $\PRAF'$.

\begin{figure*}[t]
\centering
\begin{minipage}[t]{0.485\textwidth}
\centering
\textbf{(a) World projection and probability}\par\smallskip
\resizebox{\linewidth}{!}{%
\begin{tikzpicture}[
  >=stealth,
  argument/.style={draw,circle,minimum size=6mm,inner sep=0pt,font=\small},
  virtual/.style={argument,fill=black!12},
  world/.style={draw,rounded corners=1pt,align=center,inner sep=4pt,font=\small}
]
  \node[argument] (u0) at (0,0) {$u$};
  \node[argument] (v0) at (2.1,0) {$v$};
  \draw[->,dashed] (u0) -- node[above,font=\small] {$r:p_r$} (v0);
  \node[font=\large] at (3.25,0) {$\Longrightarrow$};
  \node[argument] (u1) at (4.35,0) {$u$};
  \node[virtual] (a1) at (5.95,0) {$a^1_r$};
  \node[virtual] (a2) at (7.55,0) {$a^2_r$};
  \node[argument] (v1) at (9.15,0) {$v$};
  \draw[->] (u1) -- (a1);
  \draw[->] (a1) -- (a2);
  \draw[->] (a2) -- (v1);
  \node[font=\scriptsize] at (5.95,-0.65) {$P_{\A}'=1$};
  \node[font=\scriptsize] at (7.55,-0.65) {$P_{\A}'=p_r$};
  \node[font=\scriptsize] at (6.75,-1.05) {all three attacks are certain};

  \draw[dashed,rounded corners=2pt] (0.15,-1.55) rectangle (3.85,-4.15);
  \node[font=\small] at (2,-1.8) {free choices in $\pi^{-1}(G)$};
  \node[world] (gplus) at (2,-2.55)
    {$G'_+:a^2_r\in B'$\\factor $p_r$};
  \node[world] (gminus) at (2,-3.55)
    {$G'_-:a^2_r\notin B'$\\factor $1-p_r$};
  \node[world] (g) at (7.2,-3.05)
    {$G=\pi(G'_+)=\pi(G'_-)$\\[1pt]
     $u\notin B$ or $v\notin B$};
  \draw[->] (gplus.east) -- node[above,font=\small] {$\pi$} (g.west);
  \draw[->] (gminus.east) -- node[below,font=\small] {$\pi$} (g.west);

\end{tikzpicture}%
}
\end{minipage}
\hfill
\begin{minipage}[t]{0.485\textwidth}
\centering
\textbf{(b) Forced labels on the virtual arguments}\par\smallskip
\resizebox{\linewidth}{!}{%
\begin{tikzpicture}[
  >=stealth,
  status/.style={draw,minimum width=1.55cm,minimum height=6mm,
    inner sep=2pt,font=\small},
  virtual/.style={status,fill=black!12},
  heading/.style={font=\small}
]
  \node[heading] at (0,0) {$\ell(u)$};
  \node[font=\scriptsize] at (5,-0.35) {when present};
  \node[heading] at (2.5,0) {$\widehat\ell(a^1_r)$};
  \node[heading] at (5,0) {$\widehat\ell(a^2_r)$};
  \node[heading] at (8.2,0) {effect on $v$};

  \node[status] (in0) at (0,-0.9) {\IN};
  \node[virtual] (out1) at (2.5,-0.9) {\OUT};
  \node[virtual] (in2) at (5,-0.9) {\IN};
  \node[heading] at (8.2,-0.9) {same as $u\to v$};
  \draw[->] (in0) -- (out1);
  \draw[->] (out1) -- (in2);

  \node[status] (out0) at (0,-1.9) {\OUT};
  \node[virtual] (in1) at (2.5,-1.9) {\IN};
  \node[virtual] (out2) at (5,-1.9) {\OUT};
  \node[heading] at (8.2,-1.9) {same as $u\to v$};
  \draw[->] (out0) -- (in1);
  \draw[->] (in1) -- (out2);

  \node[status] (undec0) at (0,-2.9) {\UNDEC};
  \node[virtual] (undec1) at (2.5,-2.9) {\UNDEC};
  \node[virtual] (undec2) at (5,-2.9) {\UNDEC};
  \node[heading] at (8.2,-2.9) {same as $u\to v$};
  \draw[->] (undec0) -- (undec1);
  \draw[->] (undec1) -- (undec2);

  \node[status,dashed] (absent0) at (0,-3.9) {$u\notin B$};
  \node[virtual] (absentin1) at (2.5,-3.9) {\IN};
  \node[virtual] (absentout2) at (5,-3.9) {\OUT};
  \node[heading] at (8.2,-3.9) {no effect on $v$};
  \draw[->] (absent0) -- (absentin1);
  \draw[->] (absentin1) -- (absentout2);

\end{tikzpicture}%
}
\end{minipage}
\caption{Proof illustration for Lemma~\ref{prop:recast}. Panel (a) shows the
structure change and the projection of possible worlds. When an endpoint is absent, the two choices for $a^2_r$ lie in the same fibre and their probability factors sum to one. 
Here, $G'_+$ (resp. $ G'_-$) refer to any graph in the fibre $\pi^{-1}(G)$ which contains (resp. does not contain) $a^2_r$.
Panel (b) shows that the forced virtual labels, when $a^2_r$ is present, give it the same effect as $u$ whenever $u$ is present, and no effect otherwise.}
\label{fig:recast-proof-map}
\end{figure*}
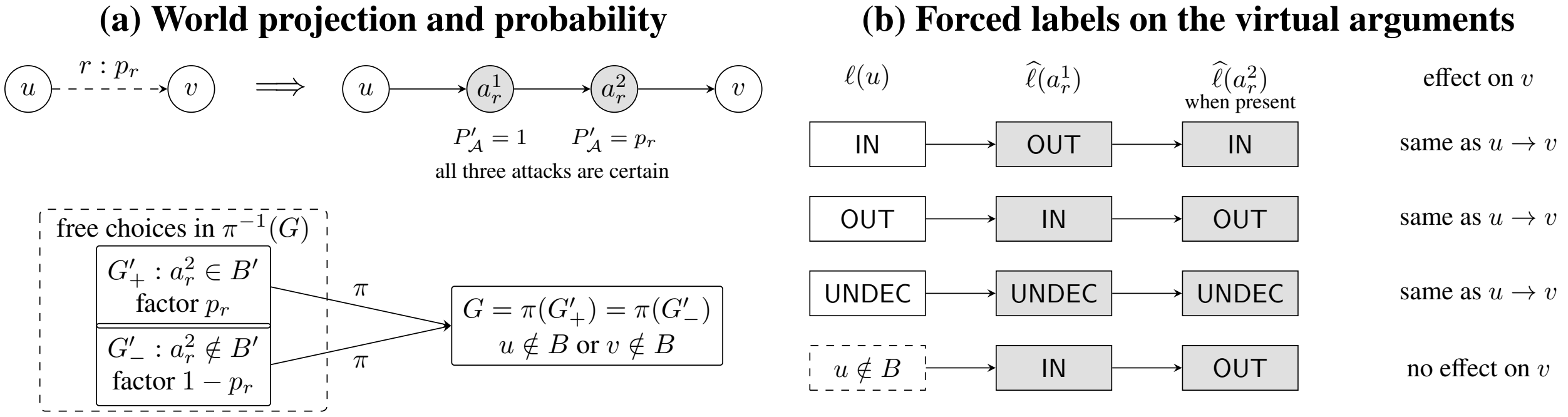

We first make the correspondence between possible worlds precise. For an induced graph $G'=(B',E')$ of $\PRAF'$, put $B=B'\cap\A$ and define $\pi(G')=(B,E)$ by
\[
\begin{aligned}
E={}&((\C\setminus U)\cap(B\times B))\\
&{}\cup\{r\in U\cap(B\times B)\mid a^2_r\in B'\}.
\end{aligned}
\]
Thus an uncertain attack between present original arguments occurs in $\pi(G')$ exactly when its probabilistic virtual argument occurs in $G'$. Hence $\pi(G')\in\I(\PRAF)$.

Conversely, fix $G=(B,E)\in\I(\PRAF)$. Then, the fibre $\pi^{-1}(G) = \{ G'\in \I(\PRAF') \mid \pi(G') = G\}$ consists exactly of the worlds containing the original arguments $B$, every $a^1_r$, and satisfying, whenever $u,v\in B$,
\[
a^2_r\in B'\quad\Longleftrightarrow\quad r\in E.
\]
If at least one endpoint of $r$ is absent, the presence of $a^2_r$ is free. Therefore $\pi$ is surjective. Write $p_r=\PC(r)$ and
\[
q(B)=\prod_{a\in B}\PA(a)
\prod_{a\in\A\setminus B}(1-\PA(a)).
\]
Summing over the free virtual arguments gives
\begin{align*}
\sum_{G'\in\pi^{-1}(G)}P^I_{\PRAF'}(G')
&=q(B)\prod_{r\in E\cap U}p_r\\
&\quad\cdot\prod_{r\in(U\cap(B\times B))\setminus E}(1-p_r)\\
&\quad\cdot\prod_{r\in U\setminus(B\times B)}(p_r+1-p_r)\\
&=P^I_\PRAF(G).
\end{align*}
This proves the required probability preservation for each fibre, including the cases where one or both endpoints of an uncertain attack are absent.

It remains to prove label preservation. Define
$\overline{\IN}=\OUT$, $\overline{\OUT}=\IN$, and
$\overline{\UNDEC}=\UNDEC$. Fix $G=(B,E)$ and $G'\in\pi^{-1}(G)$. Every complete labelling $\ell$ of $G$ has a unique extension $\widehat\ell$ to $G'$ given by
\[
\widehat\ell(a^1_r)=
\begin{cases}
\overline{\ell(u)}&u\in B,\\
\IN&u\notin B,
\end{cases}
\qquad
\widehat\ell(a^2_r)=
\begin{cases}
\ell(u)&u\in B,\\
\OUT&u\notin B,
\end{cases}
\]
where the second equation applies when $a^2_r$ is present. These labels are forced because $a^1_r$ is either unattacked or attacked only by $u$, and $a^2_r$ is attacked only by $a^1_r$. If $u,v\in B$ and $a^2_r$ is present, then $r\in E$ and $a^2_r$ has the same label as $u$, so its attack on $v$ has exactly the effect of $u\to v$. If $u\notin B$, a present $a^2_r$ is $\OUT$ and has no effect on $v$. It follows that $\widehat\ell$ is complete. Conversely, restricting any complete labelling of $G'$ to $B$ gives a complete labelling of $G$, and the virtual labels are forced by these equations. Extension and restriction are therefore inverse, label-preserving bijections.

The bijection also preserves the selected semantics. If
$\operatorname{In}(\ell_1)\subseteq\operatorname{In}(\ell_2)$, then completeness gives
$\operatorname{Out}(\ell_1)\subseteq\operatorname{Out}(\ell_2)$.
Now $a^1_r$ is $\IN$ exactly when $u$ is absent or $\ell(u)=\OUT$, while a present $a^2_r$ is $\IN$ exactly when $u$ is present and $\ell(u)=\IN$. Consequently,
\[
\operatorname{In}(\widehat\ell_1)
\subseteq\operatorname{In}(\widehat\ell_2),
\]
and the converse follows by restriction. The bijection is an order isomorphism under inclusion of $\IN$-labelled arguments, so it preserves the grounded and preferred labellings. It preserves stable labellings because $\ell$ has no $\UNDEC$ label exactly when $\widehat\ell$ has none. In particular, it also preserves the absence of stable labellings.

Thus, for every original $a$, label $X$, semantics $\sigma$, mode $S$, and $G'\in\pi^{-1}(G)$,
\[
\delta_{G'}^{\sigma,S,X}(a)=\delta_G^{\sigma,S,X}(a).
\]
Regrouping the worlds of $\PRAF'$ by the fibres of $\pi$ yields
\begin{align*}
P_{\PRAF'}^{\sigma,S,X}(a)
&=\sum_{G\in\I(\PRAF)}\sum_{G'\in\pi^{-1}(G)}
P^I_{\PRAF'}(G')\delta_{G'}^{\sigma,S,X}(a)\\
&=\sum_{G\in\I(\PRAF)}P^I_\PRAF(G)
\delta_G^{\sigma,S,X}(a)
=P_\PRAF^{\sigma,S,X}(a).
\end{align*}
\end{proof}

\section{Single-Valued Principles}\label{app:principles}

For completeness we restate the standard (single-valued) gradual-semantics principles~\citep{amgoud2017acceptability,DBLP:journals/ai/AmgoudDV22}, adapted to the weighted setting and our notation. The numbering in this section is local to the supplement. We allow paths of length zero when stating directionality.

\begin{principle}[Anonymity]
$\Gamma$ satisfies anonymity iff for all $\WAF=(\A,\C,w)$ and $\WAF'=(\A',\C',w')$ and every isomorphism $f:\WAF\to\WAF'$, for all $a\in\A$, $ \deg^{\WAF}_{\Gamma}(a) \,=\, \deg^{\WAF'}_{\Gamma}(f(a)).$
\end{principle}

\begin{principle}[Independence]
$\Gamma$ satisfies independence iff for all $\WAF=(\A,\C,w)$ and $\WAF'=(\A',\C',w')$ with $\A\cap\A'=\emptyset$, for all $a\in\A$, $\deg^{\WAF}_{\Gamma}(a) \,=\, \deg^{\WAF\oplus\WAF'}_{\Gamma}(a).$
\end{principle}

\begin{principle}[Directionality]
$\Gamma$ satisfies directionality iff for any $\WAF=(\A,\C,w)$, for any $a,b\in\A$, letting $\WAF'=(\A,\C\cup\{(a,b)\},w)$, for all $x\in\A$ such that there is no directed path from $b$ to $x$ in $(\A,\C)$, $\deg^{\WAF}_{\Gamma}(x) \,=\, \deg^{\WAF'}_{\Gamma}(x)$.

\end{principle}

\begin{principle}[Maximality]
$\Gamma$ satisfies maximality iff for any $\WAF=(\A,\C,w)$ and any $a\in\A$, if $\Att_{\WAF}(a)=\emptyset$, then $\deg^{\WAF}_{\Gamma}(a) \,=\, w(a).$
\end{principle}

\begin{principle}[Weakening]
$\Gamma$ satisfies weakening iff for any $\WAF=(\A,\C,w)$ and any $a\in\A$, if there exists $b\in\Att_{\WAF}(a)$ such that $\deg^{\WAF}_{\Gamma}(b)>0$, then
$\deg^{\WAF}_{\Gamma}(a) \,\le\, w(a).$
\end{principle}

\begin{principle}[Strict Weakening]
$\Gamma$ satisfies strict weakening iff for any $\WAF=(\A,\C,w)$ and any $a\in\A$, if $w(a)>0$ and there exists $b\in\Att_{\WAF}(a)$ such that $\deg^{\WAF}_{\Gamma}(b)>0$, then $\deg^{\WAF}_{\Gamma}(a) \,<\, w(a)$.

\end{principle}

\begin{principle}[Weakening Soundness]
$\Gamma$ satisfies weakening soundness iff for any $\WAF=(\A,\C,w)$ and any $a\in\A$, if $\deg^{\WAF}_{\Gamma}(a) < w(a)$, then there exists $b\in\Att_{\WAF}(a)$ such that $\deg^{\WAF}_{\Gamma}(b)>0$.
\end{principle}

\begin{principle}[Resilience]
$\Gamma$ satisfies resilience iff for any $\WAF=(\A,\C,w)$ and any $a\in\A$, if $w(a)>0$, then $\deg^{\WAF}_{\Gamma}(a)>0$.
\end{principle}

\begin{principle}[Proportionality]
$\Gamma$ satisfies proportionality iff for any $\WAF=(\A,\C,w)$ and all $a,b\in\A$ such that $w(a)\ge w(b)$ and $\Att_{\WAF}(a)=\Att_{\WAF}(b)$, $\deg^{\WAF}_{\Gamma}(a) \,\ge\, \deg^{\WAF}_{\Gamma}(b).$
\end{principle}

\begin{principle}[Strict Proportionality]
$\Gamma$ satisfies strict proportionality iff for any $\WAF=(\A,\C,w)$ and all $a,b\in\A$ such that $w(a)>w(b)$, $\Att_{\WAF}(a)=\Att_{\WAF}(b)$, and $\deg^{\WAF}_{\Gamma}(a)>0$, $
  \deg^{\WAF}_{\Gamma}(a) \,>\, \deg^{\WAF}_{\Gamma}(b).
$
\end{principle}

\begin{principle}[Monotony]
$\Gamma$ satisfies monotony iff for any $\WAF=(\A,\C,w)$ and all $a,b\in\A$ such that $w(a)=w(b)$ and $\Att_{\WAF}(a)\subseteq \Att_{\WAF}(b)$,
$
  \deg^{\WAF}_{\Gamma}(a) \,\ge\, \deg^{\WAF}_{\Gamma}(b).
$
\end{principle}

\begin{principle}[Neutrality]
$\Gamma$ satisfies neutrality iff for any $\WAF=(\A,\C,w)$ and all $a,b,x\in\A$ such that $w(a)=w(b)$, $\Att_{\WAF}(a)=\emptyset$, $\Att_{\WAF}(b)=\{x\}$, and $\deg^{\WAF}_{\Gamma}(x)=0$,
$  \deg^{\WAF}_{\Gamma}(a) \,=\, \deg^{\WAF}_{\Gamma}(b).$
\end{principle}

\begin{principle}[Reinforcement]
$\Gamma$ satisfies reinforcement iff for any $\WAF=(\A,\C,w)$ and all $a,b,x,y\in\A$ such that $w(a)=w(b)$, $\Att_{\WAF}(a)=\{x\}$, $\Att_{\WAF}(b)=\{y\}$, and $\deg^{\WAF}_{\Gamma}(y)\ge \deg^{\WAF}_{\Gamma}(x)$,
$  \deg^{\WAF}_{\Gamma}(a) \,\ge\, \deg^{\WAF}_{\Gamma}(b).$

\end{principle}

\begin{principle}[Strict Reinforcement]
$\Gamma$ satisfies strict reinforcement iff for any $\WAF=(\A,\C,w)$ and all $a,b,x,y\in\A$ such that $w(a)=w(b)$, $\deg^{\WAF}_{\Gamma}(a)>0$, $\Att_{\WAF}(a)=\{x\}$, $\Att_{\WAF}(b)=\{y\}$, and $\deg^{\WAF}_{\Gamma}(y)> \deg^{\WAF}_{\Gamma}(x)$,
$  \deg^{\WAF}_{\Gamma}(a) \,>\, \deg^{\WAF}_{\Gamma}(b).$

\end{principle}

\begin{principle}[Symmetry]
$\Gamma$ satisfies symmetry iff for any $\WAF=(\A,\C,w)$ and all $a,b\in\A$ such that $w(a)=w(b)$ and $\Att_{\WAF}(a)=\Att_{\WAF}(b)$,
$  \deg^{\WAF}_{\Gamma}(a) \,=\, \deg^{\WAF}_{\Gamma}(b).
$
\end{principle}

\begin{principle}[Equivalence]
$\Gamma$ satisfies equivalence iff for any $\WAF=(\A,\C,w)$ and all $a,b\in\A$ such that $w(a)=w(b)$, there exists a bijection $f:\Att_{\WAF}(a)\to \Att_{\WAF}(b)$ such that for all $x\in\Att_{\WAF}(a)$,
$  \deg^{\WAF}_{\Gamma}(x) \,=\, \deg^{\WAF}_{\Gamma}(f(x)),$
then $\deg^{\WAF}_{\Gamma}(a)=\deg^{\WAF}_{\Gamma}(b)$.
\end{principle}

\begin{principle}[Invariance]
$\Gamma$ satisfies invariance iff for any $\WAF=(\A,\C,w)$ and all $a,b,a',b',x,y\in\A$ such that $w(a)=w(a')=w(b)=w(b')$, $\Att_{\WAF}(a')=\Att_{\WAF}(a)\cup\{x\}$ with $x\notin\Att_{\WAF}(a)$, $\Att_{\WAF}(b')=\Att_{\WAF}(b)\cup\{y\}$ with $y\notin\Att_{\WAF}(b)$, and $\deg^{\WAF}_{\Gamma}(x)=\deg^{\WAF}_{\Gamma}(y)$, the following holds:
if $\deg^{\WAF}_{\Gamma}(a)\ge \deg^{\WAF}_{\Gamma}(b)$ then $\deg^{\WAF}_{\Gamma}(a')\ge \deg^{\WAF}_{\Gamma}(b')$.
\end{principle}

\begin{principle}[Strict Invariance]\leavevmode\par
$\Gamma$ satisfies strict invariance iff, for every
$\WAF=(\A,\C,w)$ and all $a,b,a',b',x,y\in\A$ with
$w(a)=w(a')=w(b)=w(b')$, whenever
\begin{align*}
\Att_{\WAF}(a')&=\Att_{\WAF}(a)\cup\{x\},
  &x&\notin\Att_{\WAF}(a),\\
\Att_{\WAF}(b')&=\Att_{\WAF}(b)\cup\{y\},
  &y&\notin\Att_{\WAF}(b),
\end{align*}
$\deg^{\WAF}_{\Gamma}(x)=\deg^{\WAF}_{\Gamma}(y)$ and
$\deg^{\WAF}_{\Gamma}(a')>0$, the following holds: if
$\deg^{\WAF}_{\Gamma}(a)>\deg^{\WAF}_{\Gamma}(b)$, then
$\deg^{\WAF}_{\Gamma}(a')>\deg^{\WAF}_{\Gamma}(b')$.
\end{principle}

\begin{principle}[Cardinality Precedence]
$\Gamma$ satisfies cardinality precedence (CP) iff for any $\WAF=(\A,\C,w)$ and all $a,b\in\A$ such that $w(a)=w(b)$ and $\deg^{\WAF}_{\Gamma}(a)>0$, and $\bigl|\{x\in \Att_{\WAF}(a) \mid \deg^{\WAF}_{\Gamma}(x)>0\}\bigr| \,<\, \bigl|\{y\in \Att_{\WAF}(b) \mid \deg^{\WAF}_{\Gamma}(y)>0\}\bigr|$ then 
$  \deg^{\WAF}_{\Gamma}(a) \,>\, \deg^{\WAF}_{\Gamma}(b).$

\end{principle}

\begin{principle}[Quality Precedence]
$\Gamma$ satisfies quality precedence (QP) iff for any $\WAF=(\A,\C,w)$ and all $a,b\in\A$ such that $w(a)=w(b)$ and $\deg^{\WAF}_{\Gamma}(a)>0$, if there exists $y\in \Att_{\WAF}(b)$ such that $\deg^{\WAF}_{\Gamma}(y)>0$ and for all $x\in \Att_{\WAF}(a)$,
$  \deg^{\WAF}_{\Gamma}(y) \,>\, \deg^{\WAF}_{\Gamma}(x),$
then $\deg^{\WAF}_{\Gamma}(a) > \deg^{\WAF}_{\Gamma}(b)$.
\end{principle}

\begin{principle}[Compensation]
$\Gamma$ satisfies compensation iff it violates both CP and QP.
\end{principle}

\section{Proof of Component Hardness}

We give details for the component-hardness proposition in the main paper.

\paragraph{Acceptance.}
Given a Boolean formula $\varphi$ in $n$ variables, take a fresh unattacked argument $v_i$ of weight $1/2$ for each variable. Presence encodes true. Choose a polynomial-size acyclic Boolean circuit for $\varphi$ using NOR, with fan-in one for negation if needed. For each gate introduce a certain argument whose attackers are precisely the arguments corresponding to its inputs. All attacks are certain. Include a certain output gate (two successive negations suffice if the output is a bare variable). In an induced acyclic graph the unique complete labelling is two-valued and is grounded, preferred and stable. In topological order every gate is \IN{} exactly when none of its inputs is \IN{}, where an absent variable input is false. Thus the output argument is \IN{} in precisely the worlds corresponding to satisfying assignments, each of probability $2^{-n}$. An exact degree query and polynomial-time multiplication by $2^n$ recover $\#\mathrm{SAT}(\varphi)$. This establishes the lower bound for both reasoning modes without invoking any convention about sceptical inference on an empty family. The construction uses only the weights $1/2$ and $1$. For transfer of independent-PrAF results when their event conventions match ours, the compilation in Section~1 adds two arguments and three certain attacks per replaced attack and copies each rational probability without increasing its encoding length.

\paragraph{Rejection.}
For a queried argument $a$, add a certain sink $g$ with sole incoming attack $a\to g$. In every world, restriction to the old graph and the forced extension on $g$ are inverse on complete labellings. If $a$ is absent, $g$ is \IN{}. Otherwise $g$ is \OUT{}, \IN{}, or \UNDEC{} according as $a$ is \IN{}, \OUT{}, or \UNDEC{}. If old \IN{} sets are ordered by inclusion, so are the old \OUT{} sets (each is the set of arguments attacked by an \IN{} argument). Therefore the new \IN{} sets preserve the inclusion order; restriction gives the converse. This preserves the least and maximal complete labellings. The extension adds no \UNDEC{} label to a stable labelling, and any stable labelling restricts to a stable labelling. In particular, worlds with no stable labelling have no stable labelling after the addition. The equality of indicators for $g$ being \OUT{} and $a$ being \IN{} holds in both modes, including when $a$ is absent and when no labelling is selected. Adding a certain argument preserves the original world masses, so $\OUT_S(g)=\IN_S(a)$.

\paragraph{Undecidedness.}
Use a fresh certain argument $g$ with attacks $a\to g$ and $g\to g$ and no outgoing attack to the original graph. In each complete labelling, $g$ cannot be \IN{} because it attacks itself. It is \OUT{} exactly when a present $a$ is \IN{}, and is forced to be \UNDEC{} otherwise. Restriction and forced extension are inverse on complete labellings. The \IN{} sets are identical before and after extension, so grounded and preferred labelling selection is preserved. These families are nonempty in every world. Sceptical \UNDEC{} for $g$ is the complement of credulous \IN{} for $a$, and credulous \UNDEC{} for $g$ is the complement of sceptical \IN{} for $a$, with both identities valid when $a$ is absent. Summing the indicators proves the identities. Both gadgets add one argument and at most two attacks, so they transfer exact hardness with polynomial-time postprocessing. Stable labellings never assign \UNDEC{}.

\section{Exact Numerical Example}\label{app:numerical-example}

Consider
\[
\begin{aligned}
\A&=\{a,b,c,d,e,f\},\\
\C&=\{(c,e),(c,d),(a,d),(d,a),(a,e),\\
&\hspace{2.5em}(d,e),(e,d),(d,b),(f,f)\},
\end{aligned}
\]
with $w(a)=0.3$, $w(c)=0.5$, and all other weights equal to $1$.
Exact enumeration of its induced graphs and selected labellings gives
Table~\ref{tab:examples}. Fractions are used here to make the probability
calculations auditable; the companion script reproduces every entry.

\begin{table*}[t]
\centering
\begin{tabular}{lccccc}
\hline
Argument
& $\Lambda^{\g,s/c}_{\mathrm{PrAF}}$
& $\Lambda^{\pr,s}_{\mathrm{PrAF}}$
& $\Lambda^{\pr,c}_{\mathrm{PrAF}}$
& $\Lambda^{\st,s}_{\mathrm{PrAF}}$
& $\Lambda^{\st,c}_{\mathrm{PrAF}}$\\
\hline
$a$ & $(3/20,0,3/20)$ & $(3/20,0,0)$ & $(3/10,3/20,0)$ & $(0,0,0)$ & $(0,0,0)$\\
$b$ & $(1/2,0,1/2)$ & $(1/2,0,0)$ & $(1,1/2,0)$ & $(0,0,0)$ & $(0,0,0)$\\
$c$ & $(1/2,0,0)$ & $(1/2,0,0)$ & $(1/2,0,0)$ & $(0,0,0)$ & $(0,0,0)$\\
$d$ & $(0,1/2,1/2)$ & $(0,1/2,0)$ & $(1/2,1,0)$ & $(0,0,0)$ & $(0,0,0)$\\
$e$ & $(0,1/2,1/2)$ & $(0,13/20,0)$ & $(7/20,1,0)$ & $(0,0,0)$ & $(0,0,0)$\\
$f$ & $(0,0,1)$ & $(0,0,1)$ & $(0,0,1)$ & $(0,0,0)$ & $(0,0,0)$\\
\hline
\end{tabular}
\caption{Exact three-valued degrees for the numerical example.}
\label{tab:examples}
\end{table*}

\section{Proofs}
\label{app:proofs}
\subsection*{Anonymity}

\begin{proposition}
	The semantics \(\Gamma^{\sigma,S,\IN}_{\mathrm{PrAF}}\) satisfies \textbf{anonymity}.
\end{proposition}

\begin{proof}
Let
\[
  \WAF_1=(\A_1,\C_1,w_1)
  \qquad\text{and}\qquad
  \WAF_2=(\A_2,\C_2,w_2)
\]
be wAFs, and let \(f:\WAF_1\to \WAF_2\) be an isomorphism. The same map induces an
isomorphism between the associated PrAFs \(\PRAF_{\WAF_1}\) and \(\PRAF_{\WAF_2}\), since
argument weights are preserved and all attack probabilities are equal to \(1\).
It follows that \(f\) induces a probability-and-isomorphism-preserving bijection
	\begin{align*}
		\widehat f:I(\PRAF_{\WAF_1}) &\to I(\PRAF_{\WAF_2}),\\
		\AS &\mapsto f\rvert_\AS (\AS)
	\end{align*}
	that is, for every \(\AS\in I(\PRAF_{\WAF_1})\), $\widehat f$ is such that $ \AS \cong \widehat f(\AS)$ and
\[
  P^I_{\PRAF_{\WAF_1}}(\AS)=P^I_{\PRAF_{\WAF_2}}(\widehat f(\AS)).
\]
Moreover, since the underlying labelling semantics is invariant under
isomorphism,
\[
  \delta^{\sigma,S,\IN}_{\AS}(a)
  =
  \delta^{\sigma,S,\IN}_{\widehat f(\AS)}(f(a))
\]
for every \(a\in \A_1\). Therefore
\[
\begin{aligned}
  \deg^{\WAF_1}_{\Gamma^{\sigma,S,\IN}_{\mathrm{PrAF}}}(a)
  &=
  \sum_{\AS\in I(\PRAF_{\WAF_1})}
    P^I_{\PRAF_{\WAF_1}}(\AS)\cdot
    \delta^{\sigma,S,\IN}_{\AS}(a)\\
  &=
  \sum_{\AS\in I(\PRAF_{\WAF_1})}
    P^I_{\PRAF_{\WAF_2}}(\widehat f(\AS))\cdot
    \delta^{\sigma,S,\IN}_{\widehat f(\AS)}(f(a))\\
  &=
  \sum_{\AS\in I(\PRAF_{\WAF_2})}
    P^I_{\PRAF_{\WAF_2}}(\AS)\cdot
    \delta^{\sigma,S,\IN}_{\AS}(f(a))\\
  &=
  \deg^{\WAF_2}_{\Gamma^{\sigma,S,\IN}_{\mathrm{PrAF}}}(f(a)).
\end{aligned}
\]
Hence anonymity holds.
\end{proof}

\subsection*{Independence}

\begin{lemma}[Factorisation of induced probabilities]
Let \(\WAF=(\A,\C,w)\) and \(\WAF'=(\A',\C',w')\) be disjoint wAFs. For every
\(\AS=(B,D)\in\I(\PRAF_{\WAF\oplus\WAF'})\), there are unique
\(\AS_1\in\I(\PRAF_\WAF)\) and \(\AS_2\in\I(\PRAF_{\WAF'})\) such that
\(\AS=\AS_1\oplus\AS_2\), where \(\oplus\) here denotes disjoint union of
AFs. Moreover,
\[
  P^I_{\PRAF_{\WAF\oplus\WAF'}}(\AS_1\oplus\AS_2)
  =P^I_{\PRAF_\WAF}(\AS_1)\cdot P^I_{\PRAF_{\WAF'}}(\AS_2).
\]
\end{lemma}

\begin{proof}
Since there are no attacks between the two components, the restrictions
\[
  \AS_1=(B\cap\A,D\cap(\A\times\A)),
  \qquad
  \AS_2=(B\cap\A',D\cap(\A'\times\A'))
\]
are the unique induced graphs whose disjoint union is \(\AS\). Furthermore,
\begin{align*}
P^I_{\PRAF_{\WAF\oplus\WAF'}}(\AS)
&=\left(\prod_{u\in B\cap\A}w(u)
  \prod_{u\in\A\setminus B}(1-w(u))\right)\\
&\quad\cdot\left(\prod_{v\in B\cap\A'}w'(v)
  \prod_{v\in\A'\setminus B}(1-w'(v))\right)\\
&=P^I_{\PRAF_\WAF}(\AS_1)\cdot P^I_{\PRAF_{\WAF'}}(\AS_2).
\end{align*}
\end{proof}

\begin{proposition}
The semantics \(\Gamma^{\sigma,S,\IN}_{\mathrm{PrAF}}\) satisfies independence
for grounded and preferred semantics and fails it for stable semantics.
\end{proposition}

\begin{proof}
Let \(\WAF=(\A,\C,w)\) and \(\WAF'=(\A',\C',w')\) be disjoint wAFs, and let
\(a\in\A\). By the lemma, every induced graph of
\(\PRAF_{\WAF\oplus\WAF'}\) is uniquely \(\AS_1\oplus\AS_2\), with
\(\AS_1\in\I(\PRAF_\WAF)\) and \(\AS_2\in\I(\PRAF_{\WAF'})\). Hence
\[
\begin{aligned}
\deg^{\WAF\oplus\WAF'}_{\Gamma^{\sigma,S,\IN}_{\mathrm{PrAF}}}(a)
&=\sum_{\AS_1\in\I(\PRAF_\WAF)}
  \sum_{\AS_2\in\I(\PRAF_{\WAF'})}
  P^I_{\PRAF_\WAF}(\AS_1)P^I_{\PRAF_{\WAF'}}(\AS_2)
  \delta^{\sigma,S,\IN}_{\AS_1\oplus\AS_2}(a).
\end{aligned}
\]
For \(\sigma\in\{\g,\pr\}\), grounded and preferred labellings are evaluated
componentwise on disjoint unions, so
\[
  \delta^{\sigma,S,\IN}_{\AS_1\oplus\AS_2}(a)
  =\delta^{\sigma,S,\IN}_{\AS_1}(a).
\]
Therefore
\begin{align*}
\deg^{\WAF\oplus\WAF'}_{\Gamma^{\sigma,S,\IN}_{\mathrm{PrAF}}}(a)
&=\sum_{\AS_1\in\I(\PRAF_\WAF)}
  P^I_{\PRAF_\WAF}(\AS_1)\delta^{\sigma,S,\IN}_{\AS_1}(a)
  \sum_{\AS_2\in\I(\PRAF_{\WAF'})}P^I_{\PRAF_{\WAF'}}(\AS_2)\\
&=\deg^{\WAF}_{\Gamma^{\sigma,S,\IN}_{\mathrm{PrAF}}}(a),
\end{align*}
because the second sum is \(1\).

\textbf{Stable.} Let \(\WAF=(\{a\},\emptyset,w)\), with \(w(a)=1\), and let
\(\WAF'=(\{b\},\{(b,b)\},w')\), with \(w'(b)=1\). The unique induced AF
of \(\WAF\) has a stable labelling in which \(a\) is \(\IN\), whereas the
unique induced AF of \(\WAF\oplus\WAF'\) has no stable labelling. Thus
\[
  \deg^{\WAF\oplus\WAF'}_{\Gamma^{\st,S,\IN}_{\mathrm{PrAF}}}(a)
  =0<1=
  \deg^{\WAF}_{\Gamma^{\st,S,\IN}_{\mathrm{PrAF}}}(a),
\]
so independence fails for stable semantics.
\end{proof}

\subsection*{Directionality}

\begin{proposition}
Let \(\WAF=(\A,\C,w)\), let \(a,b\in \A\), and let
\[
  \WAF'=(\A,\C\cup\{(a,b)\},w).
\]
If \(x\in \A\) is such that there is no directed path from \(b\) to \(x\) in
\((\A,\C)\), then
\[
  \deg^{\WAF'}_{\Gamma^{\sigma,S,\IN}_{\mathrm{PrAF}}}(x)
  =
  \deg^{\WAF}_{\Gamma^{\sigma,S,\IN}_{\mathrm{PrAF}}}(x)
\]
for $\sigma$ grounded or preferred. The property does not hold for the stable semantics.
\end{proposition}

\begin{proof}
The induced graphs of \(\PRAF_\WAF\) and \(\PRAF_{\WAF'}\) can be matched by the map $i$ sending
an induced graph \(\AS=(\A_\AS,\C_\AS)\) to
\[
	i(\AS)=
  \begin{cases}
    (\A_\AS,\C_\AS\cup\{(a,b)\}) & \text{if } a,b\in \A_\AS,\\
    (\A_\AS,\C_\AS)             & \text{otherwise.}
  \end{cases}
\]
This $i$ is a bijection from \(I(\PRAF_\WAF)\) to \(I(\PRAF_{\WAF'})\) and it preserves probabilities, because the added attack has probability \(1\) and appears exactly when both endpoints are present.

	If there is no directed path from \(b\) to \(x\) in the original graph, \textbf{by directionality} of grounded and preferred semantics, we get that, for each fixed $\AS\in I(\PRAF_\WAF)$, the labelling status of $x$ is not affected by the new attack. Hence
\[
	\delta^{\sigma,S,\IN}_{\AS}(x) = \delta^{\sigma,S,\IN}_{i(\AS)}(x)
\]
for each \(\AS\).
	\begin{align*}
	  \deg^{\WAF'}_{\Gamma^{\sigma,S,\IN}_{\mathrm{PrAF}}}(x)
	  &=
	  \sum_{\AS'\in I(\PRAF_{\WAF'})}
	    P^I_{\PRAF_{\WAF'}}(\AS')\cdot
	    \delta^{\sigma,S,\IN}_{\AS'}(x)\\
	  &=
	  \sum_{\AS \in I(\PRAF_\WAF)}
	    P^I_{\PRAF_{\WAF'}}(i(\AS))\cdot
	    \delta^{\sigma,S,\IN}_{i(\AS)}(x)\\
	  &=
	  \sum_{\AS \in I(\PRAF_\WAF)}
	    P^I_{\PRAF_\WAF}(\AS)\cdot
	    \delta^{\sigma,S,\IN}_{\AS}(x)\\
	  &=
	  \deg^{\WAF}_{\Gamma^{\sigma,S,\IN}_{\mathrm{PrAF}}}(x).
	\end{align*}

	\textbf{Stable.} Consider \(\WAF=(\{a,b\},\emptyset,w)\), with
	\(w(a)=w(b)=1\), and let
	\[
	  \WAF'=(\{a,b\},\{(b,b)\},w).
	\]
	This is the case of the statement where \(x=a\) and the added attack is
	\((b,b)\). There is no directed path from \(b\) to \(a\) in \(\WAF\).
	Moreover, \(I(\PRAF_\WAF)=\{\WAF\}\) and \(I(\PRAF_{\WAF'})=\{\WAF'\}\). Hence
	\begin{align*}
	  \deg^{\WAF'}_{\Gamma^{st,S,\IN}_{\mathrm{PrAF}}}(a)
	  &=
	  P^I_{\PRAF_{\WAF'}}(\WAF')\cdot
	  \delta^{\st,S,\IN}_{\WAF'}(a)\\
	  &=
	  1\cdot 0
	  =
	  0\\
	  &<
	  1
	  =
	  1\cdot 1\\
	  &=
	  P^I_{\PRAF_\WAF}(\WAF)\cdot
	  \delta^{\st,S,\IN}_{\WAF}(a)\\
	  &=
	  \deg^{\WAF}_{\Gamma^{\st,S,\IN}_{\mathrm{PrAF}}}(a).
	\end{align*}
	Thus directionality fails for stable semantics.
\end{proof}

\subsection*{Maximality}

\begin{proposition}
Let \(\WAF=(\A,\C,w)\). If \(a\in\A\) has no attackers in \(\WAF\), then
\[
  \deg^{\WAF}_{\Gamma^{\sigma,S,\IN}_{\mathrm{PrAF}}}(a)=w(a)
\]
for grounded and preferred semantics, but not in general for stable semantics.
\end{proposition}

\begin{proof}
Let \(a\in\A\) be unattacked. For grounded and preferred semantics, every
induced AF \(\AS=(B,D)\in\I(\PRAF_\WAF)\) that contains \(a\) labels it
\(\IN\). Hence \(\delta^{\sigma,S,\IN}_{\AS}(a)=1\) exactly when
\(a\in B\), and
\begin{align*}
\deg^{\WAF}_{\Gamma^{\sigma,S,\IN}_{\mathrm{PrAF}}}(a)
&=\sum_{\substack{\AS=(B,D)\in\I(\PRAF_\WAF)\\a\in B}}
  P^I_{\PRAF_\WAF}(\AS)\\
&=w(a).
\end{align*}
The last equality holds because the total probability of the induced graphs
in which \(a\) is present is exactly \(w(a)\).

\textbf{Stable.} Consider \(\WAF=(\{a,b\},\{(b,b)\},w)\), with
\(w(a)=w(b)=1\). The argument \(a\) is unattacked, and the unique induced AF
\(\AS=(\{a,b\},\{(b,b)\})\) has no stable labelling. Thus
\begin{align*}
\deg^{\WAF}_{\Gamma^{\st,S,\IN}_{\mathrm{PrAF}}}(a)
&=P^I_{\PRAF_\WAF}(\AS)\delta^{\st,S,\IN}_{\AS}(a)\\
&=0\neq 1=w(a).
\end{align*}
Therefore maximality fails for stable semantics.
\end{proof}

\subsection*{Weakening and Strict Weakening}

\begin{proposition}
Let $\WAF=(\A,\C,w)$ and let $a,b\in\A$ with
$b\in\Att_{\WAF}(a)$ and
$\deg_{\Gamma_{\mathrm{PrAF}}^{\sigma,S,\IN}}^{\WAF}(b)>0$.
Then
\[
\deg_{\Gamma_{\mathrm{PrAF}}^{\sigma,S,\IN}}^{\WAF}(a)\leq w(a)
\]
for every semantics and mode. If $S=s$ and $w(a)>0$, the inequality is
strict.
\end{proposition}

\begin{proof}
Only induced graphs containing $a$ can contribute to its $\IN$-degree, so
\[
\deg^{\WAF}_{\Gamma^{\sigma,S,\IN}_{\mathrm{PrAF}}}(a)
\leq
\sum_{\substack{G\in\I(\PRAF_\WAF)\\a\in G}}
P^I_{\PRAF_\WAF}(G)
=w(a).
\]
This proves weakening.

Suppose now that $S=s$. The positive skeptical $\IN$-degree of $b$ yields a
positive-probability induced graph $H$ in which $b$ is skeptically $\IN$.
Let $H^+$ be $H$ with $a$ added if necessary. Since $w(a)>0$, $H^+$ also
has positive probability.

For preferred semantics, a preferred extension $E$ of $H$ contains $b$.
It remains admissible in $H^+$: every new attack from $a$ against a member
of $E$ is counterattacked by $b\to a$. Extending $E$ to a maximal
admissible set yields a preferred extension of $H^+$ containing $b$ and
therefore not $a$. For stable semantics, a stable extension of $H$
containing $b$ is already stable in $H^+$, since it attacks the only new
argument $a$. For grounded semantics, let $E$ be the grounded extension of
$H$. The same defence argument shows that $E$ remains admissible in $H^+$,
so it extends to a preferred, and hence complete, extension $E^+$ of
$H^+$. Since $b\in E^+$, we have $a\notin E^+$. The grounded extension of
$H^+$ is contained in every complete extension; in particular, it cannot
contain $a$.

Thus $H^+$ has a selected labelling in which $a$ is not $\IN$. This
positive-probability world contains $a$ but is not counted in its skeptical
$\IN$-degree. Hence
\[
\deg^{\WAF}_{\Gamma^{\sigma,s,\IN}_{\mathrm{PrAF}}}(a)
\leq w(a)-P^I_{\PRAF_\WAF}(H^+)<w(a).
\]
\end{proof}

\paragraph{Credulous counterexample.}
Strict weakening fails for credulous preferred and credulous stable
semantics. Let
$\WAF=(\{a,b\},\{(a,b),(b,a)\},w)$ with $w(a)=w(b)=1$.
Its preferred and stable labellings correspond to the extensions
$\{a\}$ and $\{b\}$. Thus $a$ and its attacker $b$ both have credulous
$\IN$-degree $1$, while $w(a)=1$.

\subsection*{Failure of weakening soundness and resilience}

\begin{proposition}
Weakening soundness fails for all semantics \(\Gamma^{\sigma,S,\IN}_{\mathrm{PrAF}}\).
\end{proposition}

\begin{proof}
Let
\[
  \WAF=(\{a,b\},\{(b,b),(b,a)\},w),
  \qquad
  w(a)=w(b)=1.
\]
The associated PrAF has a single induced graph, \(\WAF\), with probability \(1\).

In \(\WAF\), the argument \(b\) self-attacks and attacks \(a\). For grounded and
preferred semantics, the only accepted set is empty: \(b\) cannot be accepted
because of its self-attack, and \(a\) is not defended against \(b\). Hence both
arguments are labelled \(\UNDEC\). For stable semantics, there is no
stable extension: \(b\) cannot belong to a conflict-free extension, while
\(\{a\}\) does not attack \(b\).

Thus, for every \(\sigma\in\{g,pr,st\}\) and \(S\in\{s,c\}\),
\[
  \deg^{\WAF}_{\Gamma^{\sigma,S,\IN}_{\mathrm{PrAF}}}(a)
  =
  \deg^{\WAF}_{\Gamma^{\sigma,S,\IN}_{\mathrm{PrAF}}}(b)
  =
  0.
\]
Therefore, for \(a\),
\[
  \deg^{\WAF}_{\Gamma^{\sigma,S,\IN}_{\mathrm{PrAF}}}(a)=0<1=w(a),
\]
while its only attacker also has degree \(0\). Hence weakening soundness fails.
\end{proof}

\begin{proposition}
Resilience fails for every \(\Gamma^{\sigma,S,\IN}_{\mathrm{PrAF}}\).
\end{proposition}

\begin{proof}
In the framework used above, \(w(b)=1>0\) but \(b\) has
\(\IN\)-degree \(0\) under grounded and preferred semantics because it
self-attacks, and under stable semantics because no stable labelling exists.
Thus every variant violates resilience.
\end{proof}

\subsection*{(Strict) Proportionality}

\begin{proposition}
The semantics \(\Gamma^{\sigma,S,\IN}_{\mathrm{PrAF}}\) do not satisfy proportionality, for any \(\sigma\in\{g,pr,st\}\) and \(S\in\{s,c\}\).
\end{proposition}

\begin{proof}
Let
\[
  \WAF=(\{a,b,c,d\},\{(c,a),(c,b),(a,d),(d,c)\},w),
\]
where
\[
  w(a)=w(b)=\frac12,
  \qquad
  w(c)=w(d)=1.
\]
Then \(a\) and \(b\) have the same weight and the same attackers:
\[
  \Att_{\WAF}(a)=\Att_{\WAF}(b)=\{c\}.
\]
Since \(c\) and \(d\) have weight \(1\), the induced graphs are determined by
the presence or absence of \(a\) and \(b\), each case having probability
\(1/4\).

If neither \(a\) nor \(b\) is present, neither argument contributes to its
\(\IN\)-degree. If \(a\) is present and \(b\) is absent, the induced
graph on \(\{a,c,d\}\) is the directed cycle
\[
  a\to d\to c\to a.
\]
Thus \(a\) is not \(\IN\) for grounded or preferred semantics, and
there is no stable extension.

If \(b\) is present and \(a\) is absent, the induced graph on \(\{b,c,d\}\) is
the chain
\[
  d\to c\to b.
\]
Here \(b\) is \(\IN\) for grounded, preferred, and stable semantics.
Finally, if both \(a\) and \(b\) are present, the cycle
\(a\to d\to c\to a\) remains, and \(b\) is attacked by \(c\); no argument among
\(a\) and \(b\) is \(\IN\) for grounded or preferred semantics, and
there is no stable extension.

Therefore, for every \(\sigma\in\{g,pr,st\}\) and \(S\in\{s,c\}\),
\[
  \deg^{\WAF}_{\Gamma^{\sigma,S,\IN}_{\mathrm{PrAF}}}(a)=0
  \qquad\text{and}\qquad
  \deg^{\WAF}_{\Gamma^{\sigma,S,\IN}_{\mathrm{PrAF}}}(b)=\frac14.
\]
Hence
\[
  w(a)=w(b)
  \quad\text{and}\quad
  \Att_{\WAF}(a)=\Att_{\WAF}(b),
\]
but
\[
  \deg^{\WAF}_{\Gamma^{\sigma,S,\IN}_{\mathrm{PrAF}}}(a)
  <
  \deg^{\WAF}_{\Gamma^{\sigma,S,\IN}_{\mathrm{PrAF}}}(b).
\]
This contradicts proportionality.
\end{proof}

\begin{proposition}
Strict proportionality fails for every
\(\Gamma^{\sigma,S,\IN}_{\mathrm{PrAF}}\).
\end{proposition}

\begin{proof}
For grounded semantics, let
\[
\C=\{(a,x),(x,y),(y,a),(y,b)\},\qquad
(w(a),w(b),w(x),w(y))=(1/2,1/4,3/4,3/4).
\]
The arguments $a$ and $b$ have the same sole attacker $y$, but exact
enumeration gives
\[
0<\deg(a)=1/8<17/128=\deg(b).
\]

The remaining modes have three-argument witnesses. In each row below,
$w(a)=1/2$, $w(b)=1/4$, and $w(x)=3/4$; moreover
$\Att(a)=\Att(b)$. The last two columns give the exact $\IN$-degrees.
\[
\begin{array}{l l c c}
\hline
(\sigma,S)&\C&\deg(a)&\deg(b)\\
\hline
(\pr,s)&\{(b,x),(x,a),(x,b),(x,x)\}&7/32&1/4\\
(\pr,c)&\{(b,x),(x,a),(x,b)\}&7/32&1/4\\
(\st,s)&\{(b,x),(x,x)\}&7/32&1/4\\
(\st,c)&\{(b,x),(x,a),(x,b)\}&7/32&1/4\\
\hline
\end{array}
\]
Thus the higher-weight argument has positive but strictly smaller degree
in every case, contrary to strict proportionality. All fractions are
reproduced by the exact verification script.
\end{proof}

\subsection*{Monotony}

\begin{proposition}
No semantics \(\Gamma^{\sigma,S,\IN}_{\mathrm{PrAF}}\) satisfies monotony.
\end{proposition}

\begin{proof}
Use the four-argument framework from the proportionality proof:
\[
\C=\{(c,a),(c,b),(a,d),(d,c)\},\qquad
w(a)=w(b)=1/2,\quad w(c)=w(d)=1.
\]
It has \(\Att(a)=\Att(b)=\{c\}\), so in particular
\(\Att(a)\subseteq\Att(b)\), but for every semantics and mode the proof
above computes \(\deg(a)=0<1/4=\deg(b)\). The weights of \(a\) and \(b\)
are equal, so this reverses the conclusion required by monotony.
\end{proof}

\subsection*{Neutrality}

\begin{proposition}
No semantics \(\Gamma^{\sigma,S,\IN}_{\mathrm{PrAF}}\) satisfies neutrality.
\end{proposition}

\begin{proof}
For grounded and preferred semantics, let
\[
\WAF=(\{a,b,x,y\},\{(b,y),(y,x),(x,b)\},w),
\quad
w(a)=w(b)=w(y)=1,\quad w(x)=1/2.
\]
Here $\Att(a)=\emptyset$ and $\Att(b)=\{x\}$. If $x$ is absent, $a$ and
$b$ are $\IN$; if $x$ is present, $a$ is $\IN$ while the directed
three-cycle $b\to y\to x\to b$ is $\UNDEC$. Thus for both modes
\[
\deg(x)=0,\qquad \deg(a)=1,\qquad \deg(b)=1/2,
\]
which refutes neutrality.

For skeptical stable semantics, take
\[
\C=\{(b,x),(x,b)\},\qquad
w(a)=w(b)=1,\quad w(x)=1/4.
\]
Again $\Att(a)=\emptyset$ and $\Att(b)=\{x\}$. Exact enumeration gives
\[
\deg(x)=0,\qquad \deg(a)=1,\qquad \deg(b)=3/4.
\]
For credulous stable semantics, take
\[
\C=\{(a,x),(x,x),(x,b)\},\qquad
w(a)=w(b)=w(x)=1/4.
\]
The same premise holds, but
\[
\deg(x)=0,\qquad \deg(a)=1/4,\qquad \deg(b)=13/64.
\]
Hence neutrality fails in both stable modes as well.
\end{proof}

\subsection*{(Strict) Reinforcement}

\begin{proposition}
The semantics \(\Gamma^{\sigma,S,\IN}_{\mathrm{PrAF}}\) do not satisfy reinforcement or strict reinforcement for \(\sigma\in\{g,pr\}\) and \(S\in\{s,c\}\).
\end{proposition}

\begin{proof}
Let
\[
\begin{aligned}
  \WAF=(\,&\{a,b,x,y,z,q,w\},\\
  &\{(z,y),(y,b),(w,q),(q,x),(x,a),(x,w)\},w),
\end{aligned}
\]
where
\[
\begin{gathered}
  w(a)=w(b)=w(w)=1,\quad w(x)=\tfrac45,\\
  w(y)=\tfrac{9}{10},\quad w(z)=w(q)=\tfrac14.
\end{gathered}
\]
Then
\[
  \Att_{\WAF}(a)=\{x\},
  \qquad
  \Att_{\WAF}(b)=\{y\}.
\]

First consider \(y\). If \(z\) is absent, then \(y\) is unattacked and is
\(\IN\). If \(z\) is present, then \(z\) is \(\IN\) and \(y\) is
\(\OUT\). Hence, for grounded and preferred semantics,
\[
  \deg^{\WAF}_{\Gamma^{\sigma,S,\IN}_{\mathrm{PrAF}}}(y)
  =
  \frac9{10}\cdot\frac34
  =
  \frac{27}{40}.
\]
For \(x\), if \(q\) is absent, then \(x\) is
unattacked and is \(\IN\). If \(q\) is present and \(x\) is present, the
arguments \(w,q,x\) form the directed cycle
\[
  x\to w\to q\to x,
\]
so \(x\) is not \(\IN\) in the grounded or preferred labelling. Thus
\[
  \deg^{\WAF}_{\Gamma^{\sigma,S,\IN}_{\mathrm{PrAF}}}(x)
  =
  \frac45\cdot\frac34
  =
  \frac35.
\]
In particular, the antecedents of reinforcement and strict reinforcement are
satisfied:
\[
  \deg^{\WAF}_{\Gamma^{\sigma,S,\IN}_{\mathrm{PrAF}}}(y)
  =
  \frac{27}{40}
  >
  \frac35
  =
  \deg^{\WAF}_{\Gamma^{\sigma,S,\IN}_{\mathrm{PrAF}}}(x).
\]

Now consider \(a\) and \(b\). Since \(a\)'s only attacker is \(x\), and \(x\) is
never \(\OUT\) in the above cases, \(a\) is \(\IN\) exactly when
\(x\) is absent. Therefore
\[
  \deg^{\WAF}_{\Gamma^{\sigma,S,\IN}_{\mathrm{PrAF}}}(a)
  =
  1-w(x)
  =
  \frac15.
\]
By contrast, \(b\) is \(\IN\) if \(y\) is absent, and also if \(y\) is
present while \(z\) is present, because then \(z\) is \(\IN\), \(y\) is
\(\OUT\), and the only attacker of \(b\) is out. Hence
\[
  \deg^{\WAF}_{\Gamma^{\sigma,S,\IN}_{\mathrm{PrAF}}}(b)
  =
  (1-w(y))+w(y)w(z)
  =
  \frac1{10}+\frac9{10}\cdot\frac14
  =
  \frac{13}{40}.
\]
Thus
\[
  \deg^{\WAF}_{\Gamma^{\sigma,S,\IN}_{\mathrm{PrAF}}}(a)
  =
  \frac15
  <
  \frac{13}{40}
  =
  \deg^{\WAF}_{\Gamma^{\sigma,S,\IN}_{\mathrm{PrAF}}}(b),
\]
which contradicts both reinforcement and strict reinforcement.
\end{proof}

\begin{proposition}
Stable skeptical and credulous semantics satisfy neither reinforcement nor
strict reinforcement.
\end{proposition}

\begin{proof}
For skeptical stable semantics, use
\[
\C=\{(a,x),(x,a),(y,b)\}.
\]
With $w(a)=w(b)=1/4$, $w(x)=1$, and $w(y)=3/4$, exact enumeration gives
\[
\deg(x)=\deg(y)=3/4,\qquad
\deg(a)=0<1/16=\deg(b),
\]
contradicting reinforcement. With all four weights equal to $1/4$,
\[
\deg(y)=1/4>3/16=\deg(x),\qquad
0<\deg(a)=\deg(b)=3/16,
\]
so the strict premise holds but the strict conclusion does not.

For credulous stable semantics, use
\[
\C=\{(x,a),(b,y),(y,b)\}.
\]
When all four weights are $1/4$,
\[
\deg(x)=\deg(y)=1/4,\qquad
\deg(a)=3/16<1/4=\deg(b),
\]
refuting reinforcement. Finally, set $w(y)=1/2$ and leave the other
weights at $1/4$. Then
\[
\deg(y)=1/2>1/4=\deg(x),\qquad
0<\deg(a)=3/16<1/4=\deg(b),
\]
which refutes strict reinforcement.
\end{proof}

\subsection*{Symmetry}

\begin{proposition}
The semantics \(\Gamma^{\sigma,S,\IN}_{\mathrm{PrAF}}\) do not satisfy
symmetry for any \(\sigma\in\{g,pr,st\}\) and \(S\in\{s,c\}\).
\end{proposition}

\begin{proof}
Let
\[
  \WAF=(\{a,b,c,d\},\{(b,d),(d,c),(c,a),(c,b)\},w),
\]
where
\[
  w(a)=w(b)=\frac12,
  \qquad
  w(c)=w(d)=1.
\]
Then
\[
  \Att_{\WAF}(a)=\Att_{\WAF}(b)=\{c\}.
\]
Since \(c\) and \(d\) have weight \(1\), the induced graphs are determined by
the presence or absence of \(a\) and \(b\), each case having probability
\(1/4\).

If \(a\) is present and \(b\) is absent, the induced graph contains the chain
\[
  d\to c\to a,
\]
so \(a\) is \(\IN\) for grounded, preferred, and stable semantics. If
\(b\) is present, then the induced graph contains the directed cycle
\[
  b\to d\to c\to b.
\]
For grounded and preferred semantics, the arguments in this cycle are
\(\UNDEC\), and no argument among \(a\) and \(b\) is
\(\IN\). For stable semantics, there is no stable extension. Therefore,
for every \(\sigma\in\{g,pr,st\}\) and \(S\in\{s,c\}\),
\[
  \deg^{\WAF}_{\Gamma^{\sigma,S,\IN}_{\mathrm{PrAF}}}(a)=\frac14
  \qquad\text{and}\qquad
  \deg^{\WAF}_{\Gamma^{\sigma,S,\IN}_{\mathrm{PrAF}}}(b)=0.
\]
Thus \(a\) and \(b\) have the same weight and the same attackers, but different
degrees, contradicting symmetry.
\end{proof}

\subsection*{Equivalence}

\begin{proposition}
The semantics \(\Gamma^{\sigma,S,\IN}_{\mathrm{PrAF}}\) do not satisfy
equivalence for any \(\sigma\in\{g,pr,st\}\) and \(S\in\{s,c\}\).
\end{proposition}

\begin{proof}
The counterexample used for symmetry also violates equivalence. Let
\[
  \WAF=(\{a,b,c,d\},\{(b,d),(d,c),(c,a),(c,b)\},w),
\]
where
\[
  w(a)=w(b)=\frac12,
  \qquad
  w(c)=w(d)=1.
\]
Then
\[
  \Att_{\WAF}(a)=\Att_{\WAF}(b)=\{c\}.
\]
The identity map \(f:\Att_{\WAF}(a)\to\Att_{\WAF}(b)\), defined by \(f(c)=c\), is a
bijection and trivially preserves the degree of the unique attacker:
\[
  \deg^{\WAF}_{\Gamma^{\sigma,S,\IN}_{\mathrm{PrAF}}}(c)
  =
  \deg^{\WAF}_{\Gamma^{\sigma,S,\IN}_{\mathrm{PrAF}}}(f(c)).
\]
However, as shown in the symmetry counterexample,
\[
  \deg^{\WAF}_{\Gamma^{\sigma,S,\IN}_{\mathrm{PrAF}}}(a)=\frac14
  \qquad\text{and}\qquad
  \deg^{\WAF}_{\Gamma^{\sigma,S,\IN}_{\mathrm{PrAF}}}(b)=0.
\]
Thus the antecedent of equivalence is satisfied, but the degrees of \(a\) and
\(b\) are different.
\end{proof}

\subsection*{Invariance}

\begin{proposition}
The semantics \(\Gamma^{\sigma,S,\IN}_{\mathrm{PrAF}}\) do not satisfy
invariance or strict invariance for \(\sigma\in\{g,pr\}\) and \(S\in\{s,c\}\).
\end{proposition}

\begin{proof}
For invariance, let
\[
\begin{aligned}
  \WAF=(\,&\{a,b,a',b',x,y,z,q,w\},\\
  &\{(z,y),(y,b'),(w,q),(q,x),(x,a'),(x,w)\},w),
\end{aligned}
\]
where
\[
\begin{gathered}
  w(a)=w(b)=w(a')=w(b')=w(w)=1,\\
  w(x)=w(y)=\tfrac45,\quad w(z)=w(q)=\tfrac14.
\end{gathered}
\]
Then
\[
  \begin{aligned}
    \Att_{\WAF}(a)&=\Att_{\WAF}(b)=\emptyset,\\
    \Att_{\WAF}(a')&=\{x\}=\Att_{\WAF}(a)\cup\{x\},\\
    \Att_{\WAF}(b')&=\{y\}=\Att_{\WAF}(b)\cup\{y\}.
  \end{aligned}
\]
As in the reinforcement counterexample with \(w(y)=4/5\), for grounded and
preferred semantics,
\[
  \deg^{\WAF}_{\Gamma^{\sigma,S,\IN}_{\mathrm{PrAF}}}(x)
  =
  \deg^{\WAF}_{\Gamma^{\sigma,S,\IN}_{\mathrm{PrAF}}}(y)
  =
  \frac35.
\]
Moreover, \(a\) and \(b\) are unattacked arguments of weight \(1\), hence
\[
  \deg^{\WAF}_{\Gamma^{\sigma,S,\IN}_{\mathrm{PrAF}}}(a)
  =
  1
  =
  \deg^{\WAF}_{\Gamma^{\sigma,S,\IN}_{\mathrm{PrAF}}}(b).
\]
However,
\[
  \deg^{\WAF}_{\Gamma^{\sigma,S,\IN}_{\mathrm{PrAF}}}(a')
  =
  1-w(x)
  =
  \frac15,
\]
whereas
\[
  \deg^{\WAF}_{\Gamma^{\sigma,S,\IN}_{\mathrm{PrAF}}}(b')
  =
  (1-w(y))+w(y)w(z)
  =
  \frac15+\frac45\cdot\frac14
  =
  \frac25.
\]
Thus the antecedent of invariance is satisfied, but
\[
  \deg^{\WAF}_{\Gamma^{\sigma,S,\IN}_{\mathrm{PrAF}}}(a')
  <
  \deg^{\WAF}_{\Gamma^{\sigma,S,\IN}_{\mathrm{PrAF}}}(b').
\]

For strict invariance, add a fresh argument \(c\) of weight \(1/20\) attacking
both \(b\) and \(b'\). Formally, let
\[
  \WAF'=(\A',\C',w')
\]
be obtained from \(\WAF\) by adding \(c\) with
\[
  w'(c)=\frac1{20},
  \qquad
  \C'=\C\cup\{(c,b),(c,b')\},
\]
and leaving all other weights unchanged. Then
\[
  \begin{aligned}
    \Att_{\WAF'}(a)&=\emptyset,\\
    \Att_{\WAF'}(b)&=\{c\},\\
    \Att_{\WAF'}(a')&=\{x\}=\Att_{\WAF'}(a)\cup\{x\},\\
    \Att_{\WAF'}(b')&=\{c,y\}=\Att_{\WAF'}(b)\cup\{y\}.
  \end{aligned}
\]
The added argument \(c\) does not affect the degrees of \(x\) and \(y\), so
\[
  \deg^{\WAF'}_{\Gamma^{\sigma,S,\IN}_{\mathrm{PrAF}}}(x)
  =
  \deg^{\WAF'}_{\Gamma^{\sigma,S,\IN}_{\mathrm{PrAF}}}(y)
  =
  \frac35.
\]
Also,
\[
  \deg^{\WAF'}_{\Gamma^{\sigma,S,\IN}_{\mathrm{PrAF}}}(a)=1
  \qquad\text{and}\qquad
  \deg^{\WAF'}_{\Gamma^{\sigma,S,\IN}_{\mathrm{PrAF}}}(b)=1-w'(c)=\frac{19}{20}.
\]
Hence
\[
  \deg^{\WAF'}_{\Gamma^{\sigma,S,\IN}_{\mathrm{PrAF}}}(a)
  >
  \deg^{\WAF'}_{\Gamma^{\sigma,S,\IN}_{\mathrm{PrAF}}}(b).
\]
On the other hand,
\[
  \deg^{\WAF'}_{\Gamma^{\sigma,S,\IN}_{\mathrm{PrAF}}}(a')
  =
  \frac15
  >
  0,
\]
while \(b'\) is \(\IN\) exactly when \(c\) is absent and either \(y\) is
absent, or \(y\) is present and attacked by \(z\). Therefore
\[
  \deg^{\WAF'}_{\Gamma^{\sigma,S,\IN}_{\mathrm{PrAF}}}(b')
  =
  \left(1-\frac1{20}\right)
  \left(\frac15+\frac45\cdot\frac14\right)
  =
  \frac{19}{20}\cdot\frac25
  =
  \frac{19}{50}.
\]
Thus
\[
  \deg^{\WAF'}_{\Gamma^{\sigma,S,\IN}_{\mathrm{PrAF}}}(a')
  =
  \frac15
  <
  \frac{19}{50}
  =
  \deg^{\WAF'}_{\Gamma^{\sigma,S,\IN}_{\mathrm{PrAF}}}(b'),
\]
which contradicts strict invariance.
\end{proof}

\begin{proposition}
The semantics \(\Gamma^{st,S,\IN}_{\mathrm{PrAF}}\) do not satisfy invariance
or strict invariance, for \(S\in\{s,c\}\).
\end{proposition}

\begin{proof}
We first show that invariance fails. Let
\[
  \WAF=(\{a,b,a',b',x,y\},\C,w),
\]
where
\[
  \C=\{(x,a'),(a',a),(a',a'),(b,x),(b,y),(y,b')\},
\]
and
\[
  w(a)=w(b)=w(a')=w(b')=\frac12,
  \qquad
  w(x)=w(y)=1.
\]
Then
\[
  \Att_{\WAF}(a)=\{a'\},\qquad
  \Att_{\WAF}(a')=\{a',x\}=\Att_{\WAF}(a)\cup\{x\},
\]
and
\[
  \Att_{\WAF}(b)=\emptyset,\qquad
  \Att_{\WAF}(b')=\{y\}=\Att_{\WAF}(b)\cup\{y\}.
\]

Since \(x\) and \(y\) are always present, both are \(\IN\) exactly in
the induced graphs in which \(b\) is absent. Hence, for both skeptical and
credulous stable semantics,
\[
  \deg^{\WAF}_{\Gamma^{st,S,\IN}_{\mathrm{PrAF}}}(x)
  =
  \deg^{\WAF}_{\Gamma^{st,S,\IN}_{\mathrm{PrAF}}}(y)
  =
  \frac12.
\]
Moreover, \(a'\) is never \(\IN\), because it self-attacks. If \(b\)
and \(a'\) are both present, the induced graph has no stable labelling: \(b\)
forces \(x\) to be \(\OUT\), while \(a'\) cannot be
\(\IN\) and is then not attacked by any \(\IN\) argument.
In all other cases the stable labelling, when relevant below, is unique.

It follows that
\[
  \deg^{\WAF}_{\Gamma^{st,S,\IN}_{\mathrm{PrAF}}}(b)
  =
  w(b)(1-w(a'))=\frac14,
\]
whereas \(a\) is \(\IN\) either when \(b\) is absent, or when \(b\) is
present and \(a'\) is absent. Thus
\[
  \deg^{\WAF}_{\Gamma^{st,S,\IN}_{\mathrm{PrAF}}}(a)
  =
  w(a)\bigl((1-w(b))+w(b)(1-w(a'))\bigr)
  =
  \frac38.
\]
So
\[
  \deg^{\WAF}_{\Gamma^{st,S,\IN}_{\mathrm{PrAF}}}(a)
  \geq
  \deg^{\WAF}_{\Gamma^{st,S,\IN}_{\mathrm{PrAF}}}(b).
\]
However,
\[
  \deg^{\WAF}_{\Gamma^{st,S,\IN}_{\mathrm{PrAF}}}(a')=0,
\]
while \(b'\) is \(\IN\) exactly when \(b'\) and \(b\) are present and
\(a'\) is absent; then \(b\) forces \(y\) to be \(\OUT\). Hence
\[
  \deg^{\WAF}_{\Gamma^{st,S,\IN}_{\mathrm{PrAF}}}(b')
  =
  w(b')w(b)(1-w(a'))
  =
  \frac18.
\]
Thus the antecedent of invariance is satisfied, but
\[
  \deg^{\WAF}_{\Gamma^{st,S,\IN}_{\mathrm{PrAF}}}(a')
  <
  \deg^{\WAF}_{\Gamma^{st,S,\IN}_{\mathrm{PrAF}}}(b').
\]

We now show that strict invariance fails. Let
\[
  \WAF'=(\{a,b,a',b',x,y\},\C',w'),
\]
where
\[
  \C'=\{(b,b),(b,b'),(x,a'),(y,b')\}
\]
and all arguments have weight \(1/2\). Then
\[
  \Att_{\WAF'}(a)=\emptyset,\qquad
  \Att_{\WAF'}(a')=\{x\}=\Att_{\WAF'}(a)\cup\{x\},
\]
and
\[
  \Att_{\WAF'}(b)=\{b\},\qquad
  \Att_{\WAF'}(b')=\{b,y\}=\Att_{\WAF'}(b)\cup\{y\}.
\]
Whenever \(b\) is present, there is no stable labelling, because \(b\)
self-attacks and is not attacked by any other argument. Whenever \(b\) is
absent, the remaining induced graph is acyclic, so the stable labelling is
unique. Consequently skeptical and credulous stable semantics coincide on the
induced graphs that contribute to the degrees, and
\[
  \deg^{\WAF'}_{\Gamma^{st,S,\IN}_{\mathrm{PrAF}}}(x)
  =
  \deg^{\WAF'}_{\Gamma^{st,S,\IN}_{\mathrm{PrAF}}}(y)
  =
  \frac14.
\]
Moreover,
\[
  \deg^{\WAF'}_{\Gamma^{st,S,\IN}_{\mathrm{PrAF}}}(a)
  =
  w'(a)(1-w'(b))
  =
  \frac14
  >
  0
  =
  \deg^{\WAF'}_{\Gamma^{st,S,\IN}_{\mathrm{PrAF}}}(b).
\]
Finally,
\[
  \deg^{\WAF'}_{\Gamma^{st,S,\IN}_{\mathrm{PrAF}}}(a')
  =
  w'(a')(1-w'(b))(1-w'(x))
  =
  \frac18,
\]
and similarly
\[
  \deg^{\WAF'}_{\Gamma^{st,S,\IN}_{\mathrm{PrAF}}}(b')
  =
  w'(b')(1-w'(b))(1-w'(y))
  =
  \frac18.
\]
In particular
\[
  \deg^{\WAF'}_{\Gamma^{st,S,\IN}_{\mathrm{PrAF}}}(a')>0,
\]
but
\[
  \deg^{\WAF'}_{\Gamma^{st,S,\IN}_{\mathrm{PrAF}}}(a')
  =
  \deg^{\WAF'}_{\Gamma^{st,S,\IN}_{\mathrm{PrAF}}}(b'),
\]
so the strict conclusion
\(\deg^{\WAF'}_{\Gamma^{st,S,\IN}_{\mathrm{PrAF}}}(a')>
\deg^{\WAF'}_{\Gamma^{st,S,\IN}_{\mathrm{PrAF}}}(b')\) fails.
\end{proof}

\subsection*{Cardinality Precedence, Quality Precedence, and Compensation}

\begin{proposition}
The semantics \(\Gamma^{\sigma,S,\IN}_{\mathrm{PrAF}}\) do not satisfy
cardinality precedence or quality precedence for any
\(\sigma\in\{g,pr,st\}\) and \(S\in\{s,c\}\). Consequently, they satisfy
compensation.
\end{proposition}

\begin{proof}
First consider cardinality precedence. Let
\[
  \WAF=(\{a,b,c,d,e\},\{(c,a),(d,a),(e,b)\},w),
\]
where
\[
  w(a)=w(b)=1,
  \qquad
  w(c)=w(d)=\frac25,
  \qquad
  w(e)=\frac9{10}.
\]
This graph is acyclic, so grounded, preferred, and stable semantics coincide
on every induced graph. Moreover, \(c,d,e\) are unattacked, hence
\[
  \deg^{\WAF}_{\Gamma^{\sigma,S,\IN}_{\mathrm{PrAF}}}(c)
  =
  \deg^{\WAF}_{\Gamma^{\sigma,S,\IN}_{\mathrm{PrAF}}}(d)
  =
  \frac25,
  \qquad
  \deg^{\WAF}_{\Gamma^{\sigma,S,\IN}_{\mathrm{PrAF}}}(e)
  =
  \frac9{10}.
\]
Thus \(b\) has one positive attacker while \(a\) has two positive attackers:
\[\resizebox{\linewidth}{!}{$\displaystyle
  \left|\{z\in\Att_{\WAF}(b)\mid \deg^{\WAF}_{\Gamma^{\sigma,S,\IN}_{\mathrm{PrAF}}}(z)>0\}\right| < \left|\{z\in\Att_{\WAF}(a)\mid \deg^{\WAF}_{\Gamma^{\sigma,S,\IN}_{\mathrm{PrAF}}}(z)>0\}\right|.
$}\]
Also
\[
  \deg^{\WAF}_{\Gamma^{\sigma,S,\IN}_{\mathrm{PrAF}}}(b)
  =
  1-w(e)
  =
  \frac1{10}
  >
  0.
\]
However,
\[
  \deg^{\WAF}_{\Gamma^{\sigma,S,\IN}_{\mathrm{PrAF}}}(b)
  =
  \frac1{10}
  <
  \left(1-\frac25\right)^2
  =
  \frac9{25}
  =
  \deg^{\WAF}_{\Gamma^{\sigma,S,\IN}_{\mathrm{PrAF}}}(a).
\]
So the argument with fewer positive attackers is not strictly stronger, and
cardinality precedence fails.

For quality precedence, use the same graph but set \(w(e)=1/2\), leaving all
other weights unchanged. Then \(e\) is a positive attacker of \(b\), and
\[
  \deg^{\WAF}_{\Gamma^{\sigma,S,\IN}_{\mathrm{PrAF}}}(e)
  =
  \frac12
  >
  \frac25
  =
  \deg^{\WAF}_{\Gamma^{\sigma,S,\IN}_{\mathrm{PrAF}}}(c)
  =
  \deg^{\WAF}_{\Gamma^{\sigma,S,\IN}_{\mathrm{PrAF}}}(d).
\]
Thus \(b\) has an attacker that is strictly stronger than every attacker of
\(a\). But
\[
  \deg^{\WAF}_{\Gamma^{\sigma,S,\IN}_{\mathrm{PrAF}}}(a)
  =
  \left(1-\frac25\right)^2
  =
  \frac9{25}
  <
  \frac12
  =
  \deg^{\WAF}_{\Gamma^{\sigma,S,\IN}_{\mathrm{PrAF}}}(b),
\]
contradicting quality precedence.

Since compensation is defined as the violation of both cardinality precedence
and quality precedence, the semantics satisfy compensation.
\end{proof}

\begin{proposition}[3-valued anonymity]
For every \(\sigma\in\{g,pr,st\}\) and every \(S\in\{s,c\}\), the semantics
\(\Lambda^{\sigma,S}_{\mathrm{PrAF}}\) satisfies 3-valued anonymity. That is, for all
weighted argumentation frameworks \(\WAF=(\A,\C,w)\) and \(\WAF'=(\A',\C',w')\), for every
isomorphism \(f:\WAF\to \WAF'\), and for every \(a\in \A\),
\[
  \deg^{\WAF}_{\Lambda^{\sigma,S}_{\mathrm{PrAF}}}(a)
  =
  \deg^{\WAF'}_{\Lambda^{\sigma,S}_{\mathrm{PrAF}}}(f(a)).
\]
\end{proposition}

\begin{proof}
Let \(\WAF=(\A,\C,w)\) and \(\WAF'=(\A',\C',w')\) be two weighted argumentation frameworks,
let \(f:\WAF\to \WAF'\) be an isomorphism, and let \(a\in \A\). By the definition of
\(\Lambda^{\sigma,S}_{\mathrm{PrAF}}\), we have
\begin{multline*}
  \deg^{\WAF}_{\Lambda^{\sigma,S}_{\mathrm{PrAF}}}(a)
  =
  \bigl(
    \deg^{\WAF}_{\Gamma^{\sigma,S,\IN}_{\mathrm{PrAF}}}(a),\\
    \deg^{\WAF}_{\Gamma^{\sigma,S,\OUT}_{\mathrm{PrAF}}}(a),\;
    \deg^{\WAF}_{\Gamma^{\sigma,S,\UNDEC}_{\mathrm{PrAF}}}(a)
  \bigr).
\end{multline*}
We already know, from the anonymity proof for the corresponding one-dimensional
PrAF-based gradual semantics, that
\[
  \deg^{\WAF}_{\Gamma^{\sigma,S,\IN}_{\mathrm{PrAF}}}(a)
  =
  \deg^{\WAF'}_{\Gamma^{\sigma,S,\IN}_{\mathrm{PrAF}}}(f(a)).
\]
It remains to observe that the proof of this equality does not use any property
specific to the label \(\IN\). Indeed, the argument only uses that the
isomorphism \(f\) induces a probability-preserving bijection between the graphs
induced from the PrAF associated with \(\WAF\) and the graphs induced from the PrAF
associated with \(\WAF'\), and that the chosen labelling semantics is invariant
under isomorphism. Hence, for every
\(X\in\{\IN,\OUT,\UNDEC\}\), the same reasoning gives
\[
  \deg^{\WAF}_{\Gamma^{\sigma,S,X}_{\mathrm{PrAF}}}(a)
  =
  \deg^{\WAF'}_{\Gamma^{\sigma,S,X}_{\mathrm{PrAF}}}(f(a)).
\]
Applying this equality to the three components \(X=\IN\),
\(X=\OUT\), and \(X=\UNDEC\), the three components of
\(\deg^{\WAF}_{\Lambda^{\sigma,S}_{\mathrm{PrAF}}}(a)\) and
\(\deg^{\WAF'}_{\Lambda^{\sigma,S}_{\mathrm{PrAF}}}(f(a))\) are pairwise equal. Therefore
\[
  \deg^{\WAF}_{\Lambda^{\sigma,S}_{\mathrm{PrAF}}}(a)
  =
  \deg^{\WAF'}_{\Lambda^{\sigma,S}_{\mathrm{PrAF}}}(f(a)),
\]
as required.
\end{proof}

\begin{proposition}[3-valued independence]
For every \(\sigma\in\{g,pr\}\) and every \(S\in\{s,c\}\), the semantics
\(\Lambda^{\sigma,S}_{\mathrm{PrAF}}\) satisfies 3-valued independence. That is, for all
weighted argumentation frameworks \(\WAF=(\A,\C,w)\) and \(\WAF'=(\A',\C',w')\) such that
\(\A\cap \A'=\emptyset\), and for every \(a\in \A\),
\[
  \deg^{\WAF}_{\Lambda^{\sigma,S}_{\mathrm{PrAF}}}(a)
  =
  \deg^{\WAF\oplus \WAF'}_{\Lambda^{\sigma,S}_{\mathrm{PrAF}}}(a).
\]
\end{proposition}

\begin{proof}
The proof is again obtained componentwise from the corresponding one-dimensional
independence proof. For the \(\IN\)-component, we already know that
\[
  \deg^{\WAF}_{\Gamma^{\sigma,S,\IN}_{\mathrm{PrAF}}}(a)
  =
  \deg^{\WAF\oplus \WAF'}_{\Gamma^{\sigma,S,\IN}_{\mathrm{PrAF}}}(a)
\]
for \(\sigma\in\{g,pr\}\) and \(S\in\{s,c\}\). Inspecting that proof, the label
\(\IN\) is not used in any essential way. The argument only uses the
fact that, for grounded and preferred semantics, labellings are componentwise on
disjoint unions: the label assigned to an argument \(a\in \A\) in an induced graph
of \(\WAF\oplus \WAF'\) depends only on the restriction of that graph to \(\WAF\).

Hence the same reasoning applies to
\(X\in\{\IN,\OUT,\UNDEC\}\), giving
\[
  \deg^{\WAF}_{\Gamma^{\sigma,S,X}_{\mathrm{PrAF}}}(a)
  =
  \deg^{\WAF\oplus \WAF'}_{\Gamma^{\sigma,S,X}_{\mathrm{PrAF}}}(a).
\]
The three components of the triples are therefore pairwise equal, and so
\[
  \deg^{\WAF}_{\Lambda^{\sigma,S}_{\mathrm{PrAF}}}(a)
  =
  \deg^{\WAF\oplus \WAF'}_{\Lambda^{\sigma,S}_{\mathrm{PrAF}}}(a).
\]
Thus \(\Lambda^{\sigma,S}_{\mathrm{PrAF}}\) satisfies 3-valued independence for grounded
and preferred semantics.

For stable semantics, the corresponding one-dimensional independence principle
already fails. Since the first component of \(\Lambda^{st,S}_{\mathrm{PrAF}}\) is exactly
\(\Gamma^{st,S,\IN}_{\mathrm{PrAF}}\), the same counterexample immediately gives
a failure of 3-valued independence for \(\Lambda^{st,S}_{\mathrm{PrAF}}\).
\end{proof}

\begin{proposition}[3-valued directionality]
For every \(\sigma\in\{g,pr\}\) and every \(S\in\{s,c\}\), the semantics
\(\Lambda^{\sigma,S}_{\mathrm{PrAF}}\) satisfies 3-valued directionality. That is, for
any weighted argumentation framework \(\WAF=(\A,\C,w)\), any \(a,b\in \A\), and
\(\WAF'=(\A,\C\cup\{(a,b)\},w)\), if there is no directed path from \(b\) to
\(x\) in \((\A,\C)\), then
\[
  \deg^{\WAF}_{\Lambda^{\sigma,S}_{\mathrm{PrAF}}}(x)
  =
  \deg^{\WAF'}_{\Lambda^{\sigma,S}_{\mathrm{PrAF}}}(x).
\]
\end{proposition}

\begin{proof}
As for the previous principles, the proof is obtained componentwise from the
corresponding one-dimensional directionality proof. For the \(\IN\)-component,
we already know that
\[
  \deg^{\WAF}_{\Gamma^{\sigma,S,\IN}_{\mathrm{PrAF}}}(x)
  =
  \deg^{\WAF'}_{\Gamma^{\sigma,S,\IN}_{\mathrm{PrAF}}}(x)
\]
for \(\sigma\in\{g,pr\}\) and \(S\in\{s,c\}\).

Inspecting that proof, the label \(\IN\) is not used in any essential
way. The argument matches each graph induced from \(\WAF\) with the corresponding
graph induced from \(\WAF'\), obtained by adding the attack \((a,b)\) whenever both
endpoints are present. This matching is probability-preserving. Since grounded
and preferred labelling semantics satisfy directionality, the label of \(x\) is
unchanged whenever there is no directed path from \(b\) to \(x\) in the original
graph.

Hence, for every \(X\in\{\IN,\OUT,\UNDEC\}\),
\[
  \deg^{\WAF}_{\Gamma^{\sigma,S,X}_{\mathrm{PrAF}}}(x)
  =
  \deg^{\WAF'}_{\Gamma^{\sigma,S,X}_{\mathrm{PrAF}}}(x).
\]
The three components of the two triples are pairwise equal, and therefore
\[
  \deg^{\WAF}_{\Lambda^{\sigma,S}_{\mathrm{PrAF}}}(x)
  =
  \deg^{\WAF'}_{\Lambda^{\sigma,S}_{\mathrm{PrAF}}}(x).
\]
Thus \(\Lambda^{\sigma,S}_{\mathrm{PrAF}}\) satisfies 3-valued directionality for
grounded and preferred semantics.

For stable semantics, the corresponding one-dimensional directionality principle
already fails. Since the first component of \(\Lambda^{st,S}_{\mathrm{PrAF}}\) is exactly
\(\Gamma^{st,S,\IN}_{\mathrm{PrAF}}\), the same counterexample immediately gives
a failure of 3-valued directionality for \(\Lambda^{st,S}_{\mathrm{PrAF}}\).
\end{proof}

\begin{proposition}[Probability conservation]
The grounded semantics
\(\Lambda^{g,s}_{\mathrm{PrAF}}=\Lambda^{g,c}_{\mathrm{PrAF}}\)
satisfies probability conservation. Every preferred and stable variant
fails it in general.
\end{proposition}

\begin{proof}
Every induced graph has a unique grounded labelling, which assigns exactly
one label to each present argument. Therefore each induced graph containing
$a$ contributes its probability exactly once to the sum of the three
components, while worlds without $a$ contribute zero:
\[
\sum_{X\in\{\IN,\OUT,\UNDEC\}}
\deg^{\WAF}_{\Gamma^{g,S,X}_{\mathrm{PrAF}}}(a)
=\sum_{\substack{G\in\I(\PRAF_\WAF)\\a\in G}}
P^I_{\PRAF_\WAF}(G)=w(a).
\]

For every preferred or stable mode, consider the certain two-cycle
$a\leftrightarrow b$. Its two preferred labellings are also stable.
For $a$, the skeptical triple is $(0,0,0)$ and the credulous triple is
$(1,1,0)$. Their component sums are respectively $0$ and $2$, whereas
$w(a)=1$. Thus conservation fails in all four cases.
\end{proof}

\begin{proposition}[Probability underestimation]
Every skeptical semantics \(\Lambda^{\sigma,s}_{\mathrm{PrAF}}\), with
\(\sigma\in\{g,pr,st\}\), satisfies probability underestimation.
Grounded credulous semantics does as well. Credulous preferred and
credulous stable semantics fail it.
\end{proposition}

\begin{proof}
For a fixed induced graph, a nonempty set of selected labellings can make at
most one label skeptical; if the selected set is empty, all three indicators
are zero by definition. Hence every world containing $a$ contributes at
most its probability once:
\[
x+y+z\le
\sum_{\substack{G\in\I(\PRAF_\WAF)\\a\in G}}
P^I_{\PRAF_\WAF}(G)=w(a).
\]
Grounded credulous and skeptical readings coincide.

For the failure claims, let $a\leftrightarrow b$ with both weights $1$.
The two preferred labellings are also stable, and the credulous triple of
$a$ is $(1,1,0)$. Its sum $2$ is greater than $w(a)=1$, refuting
underestimation for both credulous modes.
\end{proof}

\begin{proposition}[Probability overestimation]
Grounded semantics and \(\Lambda^{pr,c}_{\mathrm{PrAF}}\) satisfy
probability overestimation. Skeptical preferred semantics and both stable
variants fail it.
\end{proposition}

\begin{proof}
For grounded semantics the result follows from probability conservation.
Every induced graph has at least one preferred labelling, so whenever $a$
is present, at least one label is credulously assigned to it. Consequently
\[
x+y+z\ge
\sum_{\substack{G\in\I(\PRAF_\WAF)\\a\in G}}
P^I_{\PRAF_\WAF}(G)=w(a)
\]
under credulous preferred semantics.

On the certain two-cycle $a\leftrightarrow b$, the skeptical preferred and
skeptical stable triple of $a$ is $(0,0,0)$, whose sum is below $w(a)=1$.
For credulous stable semantics, the certain self-attacking framework
$\{a\}$ has no stable labelling, so its triple is also $(0,0,0)$ despite
$w(a)=1$. Hence all three listed variants fail overestimation. The
two-cycle additionally gives credulous stable triple $(1,1,0)$, confirming
that credulous stable semantics has no bound in either direction.
\end{proof}

\begin{proposition}[Probability assignment]
Probability assignment fails for every semantics \(\Lambda^{\sigma,S}_{\mathrm{PrAF}}\),
with \(\sigma\in\{g,pr,st\}\) and \(S\in\{s,c\}\).
\end{proposition}

\begin{proof}
Consider the weighted argumentation framework
\(\WAF=(\{a,b\},\{(a,b)\},w)\), with \(w(a)=0.5\) and \(w(b)=1\). The argument
\(b\) is always present, while \(a\) is present with probability \(0.5\).

If \(a\) is present, the induced graph is \(a\to b\), and all the considered
semantics label \(b\) as \(\OUT\). If \(a\) is absent, the induced graph
contains only \(b\), and all the considered semantics label \(b\) as
\(\IN\). Hence, for every \(\sigma\in\{g,pr,st\}\) and every
\(S\in\{s,c\}\),
\[
  \deg^{\WAF}_{\Lambda^{\sigma,S}_{\mathrm{PrAF}}}(b)=(0.5,0.5,0).
\]
But \(w(b)=1\), and none of the three components \(0.5,0.5,0\) is equal to
\(1\). Therefore probability assignment fails for all the considered semantics.
\end{proof}

\begin{proposition}[3-valued maximality]
For every \(\sigma\in\{g,pr\}\) and every \(S\in\{s,c\}\), the semantics
\(\Lambda^{\sigma,S}_{\mathrm{PrAF}}\) satisfies 3-valued maximality. The principle
fails for stable semantics.
\end{proposition}

\begin{proof}
Let \(\WAF=(\A,\C,w)\), and let \(a\in \A\) be such that \(\Att_{\WAF}(a)=\emptyset\). For
grounded semantics, every induced subgraph containing \(a\) labels \(a\) as
\(\IN\), because \(a\) has no attackers. Hence \(a\) contributes to the
\(\IN\)-component exactly in the induced subgraphs where it is present,
and it never contributes to the \(\OUT\)- or \(\UNDEC\)-components. Therefore
\[
  \deg^{\WAF}_{\Lambda^{g,S}_{\mathrm{PrAF}}}(a)=(w(a),0,0).
\]

The same argument applies to preferred semantics. Indeed, every preferred
labelling extends the grounded labelling. Since unattacked arguments are labelled
\(\IN\) in the grounded labelling whenever they are present, they are
also labelled \(\IN\) in every preferred labelling. Thus, for both
skeptical and credulous preferred semantics,
\[
  \deg^{\WAF}_{\Lambda^{pr,S}_{\mathrm{PrAF}}}(a)=(w(a),0,0).
\]
So 3-valued maximality holds for grounded and preferred semantics.

For stable semantics, consider \(\WAF=(\{a,b\},\{(b,b)\},w)\), with
\(w(a)=w(b)=1\). The argument \(a\) is unattacked. However, the graph has no
stable labelling because of the isolated argument \(a\) together with the
self-attacking argument \(b\). Hence stable evaluation assigns no selected label
to \(a\), and
\[
  \deg^{\WAF}_{\Lambda^{st,S}_{\mathrm{PrAF}}}(a)=(0,0,0)
  \neq
  (1,0,0)= (w(a),0,0).
\]
Therefore 3-valued maximality fails for stable semantics.
\end{proof}

\begin{proposition}[Relations between principles]
Probability assignment implies probability overestimation. Moreover, probability
overestimation and probability underestimation together imply probability
conservation.
\end{proposition}

\begin{proof}
Let \(\WAF=(\A,\C,w)\), let \(a\in \A\), and write
\(\deg^{\WAF}_\Lambda(a)=(x,y,z)\). Suppose first that \(\Lambda\) satisfies
probability assignment. Then one of the three components is equal to \(w(a)\).
Since all components of a 3-valued gradual semantics belong to \([0,1]\), they
are nonnegative. Hence
\[
  x+y+z \geq w(a),
\]
so \(\Lambda\) satisfies probability overestimation.

Suppose now that \(\Lambda\) satisfies both probability overestimation and
probability underestimation. Then
\[
  x+y+z \geq w(a)
  \qquad\text{and}\qquad
  x+y+z \leq w(a).
\]
Therefore \(x+y+z=w(a)\), which is exactly probability conservation.
\end{proof}

\begin{proposition}[3-valued neutrality]
Every semantics \(\Lambda^{\sigma,S}_{\mathrm{PrAF}}\), with
\(\sigma\in\{g,pr,st\}\) and \(S\in\{s,c\}\), satisfies 3-valued neutrality.
Moreover, under the hypotheses of the principle, both arguments have degree
\((w(a),0,0)\).
\end{proposition}

\begin{proof}
Let \(\WAF=(\A,\C,w)\), and let \(a,b,c\in \A\) be such that \(w(a)=w(b)\),
\(\Att_{\WAF}(a)=\emptyset\), \(\Att_{\WAF}(b)=\{c\}\), and
\[
  \deg^{\WAF}_{\Lambda^{\sigma,S}_{\mathrm{PrAF}}}(c)=(0,1,0).
\]
An \(\OUT\)-degree of \(1\) implies \(w(c)=1\), and every
positive-mass world has a selected labelling in which \(c\) is \(\OUT\).
In sceptical mode every selected labelling then labels \(c\) as \(\OUT\).
In credulous mode the zero \(\IN\)- and \(\UNDEC\)-degrees exclude
either label in any selected labelling of a positive-mass world.
Thus in both modes every positive-mass world has a nonempty family
and every selected labelling makes \(c\) \(\OUT\). Whenever present,
\(a\) is unattacked and \(b\) has only the \(\OUT\) attacker \(c\).
Each therefore receives \(\IN\) in every selected labelling of every
positive-mass world containing it. Their triples are consequently
\((w(a),0,0)=(w(b),0,0)\).
\end{proof}

\begin{proposition}[3-valued crash resistance]
Grounded semantics and preferred semantics, both skeptical and credulous, satisfy
3-valued crash resistance. Stable semantics does not.
\end{proposition}

\begin{proof}
We first consider \(\sigma\in\{g,pr\}\), with \(S\in\{s,c\}\). Suppose, toward a
contradiction, that there is a weighted argumentation framework \(\WAF=(\A,\C,w)\)
that witnesses a failure of crash resistance. Let \(\WAF'=(\{c\},\emptyset,w')\),
with \(w'(c)=1\), be the framework consisting of one isolated argument.

In \(\WAF'\), the argument \(c\) is labelled \(\IN\) by grounded semantics
and by every preferred labelling. Hence, for both skeptical and credulous modes,
\[
  \deg^{\WAF'}_{\Lambda^{\sigma,S}_{\mathrm{PrAF}}}(c)=(1,0,0).
\]
By 3-valued independence for grounded and preferred semantics, adding the
disjoint component \(\WAF\) cannot change the degree of \(c\). Therefore
\[
  \deg^{\WAF'\oplus \WAF}_{\Lambda^{\sigma,S}_{\mathrm{PrAF}}}(c)=(1,0,0),
\]
which contradicts the claim that \(\WAF'\oplus \WAF\) collapses every argument to
\((0,0,0)\). Thus grounded and preferred semantics satisfy 3-valued crash
resistance.

For stable semantics, let \(\WAF=(\{b\},\{(b,b)\},w)\), with \(w(b)=1\). This
framework has no stable labelling, so
\[
  \deg^{\WAF}_{\Lambda^{st,S}_{\mathrm{PrAF}}}(b)=(0,0,0).
\]
Moreover, for every \(\WAF'\) disjoint from \(\WAF\), the disjoint union \(\WAF'\oplus \WAF\)
has no stable labelling, because the self-attacking component \(\WAF\) has none.
Consequently every argument in \(\WAF'\oplus \WAF\) receives degree \((0,0,0)\). Hence
stable semantics fails 3-valued crash resistance.
\end{proof}

\begin{proposition}[Attack effectiveness]
Attack effectiveness fails for grounded, skeptical preferred, and
skeptical stable semantics. It holds for credulous preferred and
credulous stable semantics.
\end{proposition}

\begin{proof}
For the failures, let
$\WAF=(\{a,b\},\{(a,b),(b,a)\},w)$ with $w(a)=1/2$ and $w(b)=1$,
and view $b$ as an attacker of $a$. When $a$ is absent, $b$ is $\IN$,
so $b$ has positive $\IN$-degree. Under grounded semantics, the world
containing both arguments labels both $\UNDEC$, so $a$ has zero
$\OUT$-degree. Under preferred and stable semantics, that world has one
labelling with $a$ in and one with $a$ out; hence $a$ is not skeptically
$\OUT$. This proves all three failures.

For the positive cases, suppose $b\in\Att(a)$, $w(a)>0$, and $b$ has
positive credulous $\IN$-degree. Some positive-probability world $G$ has
a selected labelling whose extension $E$ contains $b$. If $a$ is already
present, that labelling makes $a$ $\OUT$.

Otherwise add $a$, obtaining a positive-probability world $G^+$. If $E$
is preferred in $G$, then it remains admissible in $G^+$: any new attack
from $a$ against a member of $E$ is defended by $b\to a$. Every finite
admissible set is contained in a maximal admissible set, so extend $E$ to
a preferred extension $E^+$ of $G^+$. Since $b\in E^+$ attacks $a$,
the corresponding preferred labelling makes $a$ $\OUT$. If $E$ is
stable in $G$, it is already stable in $G^+$ because it attacks the new
argument $a$ through $b$. Thus a positive-probability world labels $a$
credulously $\OUT$ in either semantics, proving attack effectiveness.
\end{proof}

\begin{proposition}[3-valued \textsc{undec} propagation]
3-valued UNDEC propagation fails for grounded and preferred semantics, both
skeptical and credulous. It holds vacuously for stable semantics.
\end{proposition}

\begin{proof}
Consider the weighted argumentation framework
\(\WAF=(\{a,b,c,p\},\C,w)\), where
\[
  \C=\{(b,b),(b,a),(c,a),(p,c),(p,a)\},
\]
and
\[
  w(a)=w(b)=w(c)=1,
  \qquad
  w(p)=0.5.
\]
We use the argument \(a\) as the target. Its attackers are \(b,c,p\).

For grounded and preferred semantics, the self-attacking argument \(b\) is
labelled \(\UNDEC\), so \(b\) has positive \(\UNDEC\)-degree.
Moreover, no attacker of \(a\) has \(\IN\)-degree equal to \(1\): we have
\(x_b=0\), while \(x_c=0.5\) and \(x_p=0.5\). Thus the antecedent of 3-valued
UNDEC propagation is satisfied.

However, \(a\) is never labelled \(\UNDEC\). If \(p\) is absent, then
\(c\) is labelled \(\IN\), and therefore \(a\) is labelled
\(\OUT\). If \(p\) is present, then \(p\) is labelled \(\IN\),
and again \(a\) is labelled \(\OUT\). Hence the
\(\UNDEC\)-degree of \(a\) is \(0\), although the antecedent of the
principle holds. Therefore 3-valued UNDEC propagation fails for grounded and
preferred semantics, both skeptical and credulous.

For stable semantics, the principle holds vacuously. Stable labellings never
assign the label \(\UNDEC\). Hence no attacker can have positive
\(\UNDEC\)-degree under stable semantics, and the antecedent of the
principle is never satisfied.
\end{proof}

\begin{proposition}[Maximal positions]\label{prop:maximal-positions}
The maximal positions of the skeptical and credulous triples coincide for
grounded semantics. They need not coincide for preferred or stable semantics.
\end{proposition}

\begin{proof}
Grounded semantics has a unique labelling in every induced graph, so its two
modes coincide.

For preferred semantics, let
\[
\C=\{(c,b),(b,b),(a,d),(d,a),(b,a),(b,d)\},
\quad
w(a)=w(d)=1,\quad w(b)=w(c)=1/2.
\]
There are four equally probable worlds, determined by the presence of $b$
and $c$. If $b$ is absent (two worlds), $a$ is $\IN$ in one preferred
labelling and $\OUT$ in another. If $b$ is present and $c$ absent, the
preferred labelling is unique and makes $a$ $\UNDEC$. If both are present,
one preferred labelling makes $a$ $\IN$ and another makes it $\OUT$.
Therefore
\[
\deg_{\Lambda^{\pr,c}_{\mathrm{PrAF}}}(a)=(3/4,3/4,1/4),
\qquad
\deg_{\Lambda^{\pr,s}_{\mathrm{PrAF}}}(a)=(0,0,1/4).
\]
The credulous maximal positions are $\{\IN,\OUT\}$, while the skeptical
maximal position is $\{\UNDEC\}$.

For stable semantics, use the certain two-cycle $a\leftrightarrow b$.
Its two stable labellings give
\[
\deg_{\Lambda^{\st,c}_{\mathrm{PrAF}}}(a)=(1,1,0),
\qquad
\deg_{\Lambda^{\st,s}_{\mathrm{PrAF}}}(a)=(0,0,0).
\]
The respective maximal-position sets are
$\{\IN,\OUT\}$ and $\{\IN,\OUT,\UNDEC\}$, so they differ.
\end{proof}

\begin{center}
\begin{tabular}{lccc}
\hline
Additional observation & $\Lambda^g$ & $\Lambda^{\pr}$ & $\Lambda^{\st}$\\
\hline
Skeptical/credulous maxima coincide & \cmark & \xmark & \xmark\\
\hline
\end{tabular}
\end{center}

\section{Reproducing the Finite Checks}\label{app:verify}
From the root of the accompanying archive, run the following command using Python~3.9 or newer with assertions enabled.
\begin{quote}
\texttt{python3 verification/check\_counterexamples.py}
\end{quote}
The script uses only the Python standard library. It enumerates positive-probability worlds and complete labellings, selects the requested semantics and mode, and compares exact rational degrees with the reported values. An absent argument or an empty family of selected labellings contributes zero. A discrepancy raises an assertion error.

\begin{center}
\begin{tabular}{@{}p{0.25\linewidth}p{0.70\linewidth}@{}}
\toprule
\textbf{Location} & \textbf{Finite checks}\\
\midrule
Propositions 2--18 & Single-valued counterexamples, including strict proportionality in all five distinct combinations of semantics and mode, and both precedence witnesses.\\[3pt]
Propositions 20--26, 29--32 & Structural failures, conservation bounds, probability assignment, maximality, crash resistance, attack effectiveness, \UNDEC{} propagation and maximal coordinates.\\[3pt]
Section~\ref{app:numerical-example} & Every entry in Table~\ref{tab:examples}.\\[3pt]
Main paper & The appointment triples in both modes, the four rows of the mutual attack comparison, the three-node chain, the within-world conditions and a NOR gate. For the two hardness gadgets, the script tests all $16$ directed graphs on two labelled arguments, including loops, with all $9$ assignments of weights from $\{0,1/2,1\}$.\\
\bottomrule
\end{tabular}
\end{center}

Propositions 1, 19, 27 and 28 have general proofs without numerical witnesses. The crash-resistance test uses one disjoint extension. The proof covers all disjoint extensions. These finite checks complement the general proofs.

\bibliographystyle{aaai2027}
\bibliography{references}